\documentclass[11pt]{article}

\usepackage[final]{acl}

\usepackage{times}
\usepackage{latexsym}
\usepackage[T1]{fontenc}
\usepackage[utf8]{inputenc}
\usepackage{microtype}
\usepackage{inconsolata}

\usepackage{graphicx}
\usepackage{amsmath}
\usepackage{amssymb}
\usepackage{amsfonts}
\usepackage{booktabs}
\usepackage{placeins}
\usepackage{multirow}
\usepackage{xcolor}

\title{Separating Base-Model and RL Contributions to Math Reasoning Gains}

\author{Tomas Sikora \\ Faculty of Information Technology, Brno University of Technology \\ \texttt{isikora@fit.vut.cz}}

\begin{document}
\raggedbottom
\maketitle

\begin{abstract}
When reinforcement learning (RL) makes a language model better at math, does it teach the model where a solution needs a different choice, which choice to make there, or both? Earlier work observes that RL changes few tokens, mostly where the base model is unsure of the next token. To separate what comes from RL, we train small models (Qwen, Gemma and Llama) with GRPO on GSM8K and Countdown and compare GRPO with three non-RL baselines: random weight changes of GRPO's size, the base model's own best other tokens, and fine-tuning on the base model's correct answers (RFT). The base model largely sets where outputs change. Random weight changes of GRPO's size also change outputs mostly at uncertain positions, and taking GRPO's tokens only at the base model's $20\%$ most uncertain positions recovers $67$--$85\%$ of GRPO's GSM8K gain, against $25$--$38\%$ at random positions, so most of the gain sits where the base model is already unsure. RL, in contrast, largely decides which token is chosen. Inserting GRPO's tokens at the first ten points where the base model and GRPO disagree fixes $85$--$88\%$ of the base errors that GRPO corrects, against $34$--$52\%$ for the base model's best other tokens, and RFT gains at most a third as much as GRPO on either task. The underlying skill often already exists in the base model. Most of GRPO's correct answers are answers the base model already gives, and in Gemma, changing only the first word switches the base model to a more accurate solution style it already uses.

\end{abstract}

\section{Introduction}
\label{sec:intro}
\begin{figure*}[t]
\centering
\includegraphics[width=\textwidth]{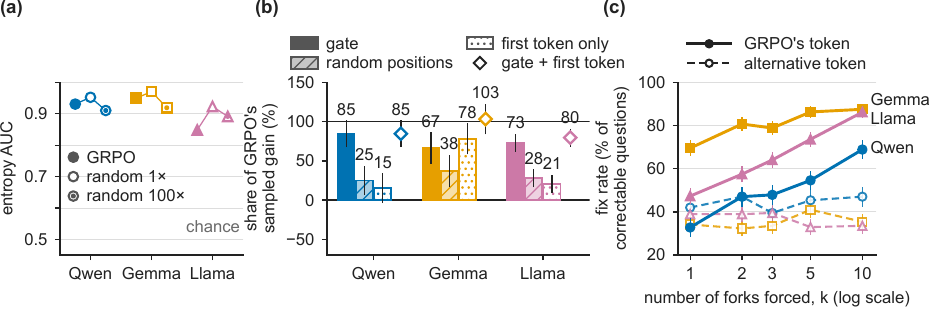}
\caption{\textbf{(a)}~Base-entropy AUC for the $10\%$ of positions where the output changes most, under GRPO and under a random weight change at $1\times$ and $100\times$ GRPO's update norm.
\textbf{(b)}~Share of GRPO's gain recovered by taking its tokens at the base's $20\%$ most uncertain positions, at as many random positions, at the first token, or at both (diamonds). $0\%$ is the base and $100\%$ is GRPO.
\textbf{(c)}~Fix rate on correctable questions when the first $k$ forks are forced to GRPO's token (filled) or to the best alternative token (hollow). Forcing every fork reproduces GRPO's answer, so its curve ends at $100\%$. Qwen: run without the KL penalty ($85\%$ at $k{=}10$ with it). Error bars show one standard error, approximate for shares.}
\label{fig:forks}
\end{figure*}

Reinforcement learning with verifiable rewards (RLVR)~\citep{shao2024deepseekmath, deepseekr1, lambert2024tulu3} is the standard way to improve reasoning in language models, and a consistent picture of what it does is emerging. RL-trained models do not solve more problems than their bases when each model gets many attempts (large pass@$k$)~\citep{yue2025limit}. The update moves few parameters~\citep{mukherjee2025sparse}, very few trained parameters suffice~\citep{tinylora2025}, and the update concentrates on tokens where the base is uncertain~\citep{wang2025entropy, cantarero2026policyshift}. Steering the base at the right moments, or inserting a few tokens of the RL model or of a stronger reasoning model, recovers much of the gain~\citep{venhoff2025base, sparse_but_critical2026, shen2026decision, wang2026cue}. Together these results suggest that RL reweights behaviours the base already has at the few points where solutions branch, and GRPO's reweighting is bounded by the base's distribution~\citep{ni2025grpotranscend}.

It is less clear which of these findings are specific to RL. We ask: when RL makes a model better at math, does it teach the model where a solution needs a different choice, which choice to make there, or both? Uncertainty alone cannot show that RL finds where to change the solution, because a random change to the weights also moves the output most where the base is unsure of the next token. Nor does a token that fixes an error show that RL chose well, because swapping one critical token often fixes the base's error~\citep{lin2024critical}, so RL's token must be compared with the base's own alternatives.

We therefore compare GRPO, a common RL method, with changes that do not come from RL. To test where the output changes, we compare GRPO with random weight changes of the same size. To test which token is chosen, we compare GRPO's token with the base's own alternative tokens and correct answers, and GRPO itself with rejection-sampling fine-tuning (RFT), which trains the base on its own correct answers and is matched to GRPO in training questions. To measure how much of the gain lies at uncertain positions, we follow \citet{huang2026beyondmagnitude}. The base and the RL model write one answer together, and the RL model picks the next token only where the base is uncertain (its entropy is high), a procedure we call the entropy gate. We gate on base entropy because it depends only on the base model, testing whether the base alone predicts where the gain sits (we compare trained-model scores in Section~\ref{sec:location}).

Overall, the base model largely sets where outputs change, while RL largely decides which token is chosen. Random weight changes of GRPO's size also move the output mostly at uncertain positions, whereas GRPO's token choices fix far more errors than the base's own alternatives. Often GRPO simply triggers a solution style the base already knows, consistent with~\citet{venhoff2025base}, who find that RL teaches a model when to invoke an existing mechanism.

We train Qwen2.5-1.5B-Instruct~\citep{qwen2025technical}, Gemma-3-1B-IT~\citep{gemma3_2025} and Llama-3.2-1B-Instruct~\citep{grattafiori2024llama3} with GRPO on GSM8K and on Countdown, where we add Qwen2.5-3B (Section~\ref{sec:setup}). As a control, we train Qwen2.5-1.5B without instruction tuning (Appendix~\ref{app:raw}).

\paragraph{Contributions.}

\noindent\textbf{C1: Where the gain sits is largely set by the base} \mbox{(\S\ref{sec:location}).} Base entropy predicts where GRPO changes the output about as well as it predicts where a random weight change of GRPO's size does \mbox{(Figure~\ref{fig:forks}a).} Taking GRPO's tokens only at the base's $20\%$ most uncertain positions recovers $67$--$85\%$ of the GSM8K gain, against $25$--$38\%$ at random positions \mbox{(Figure~\ref{fig:forks}b),} and $52$--$92\%$ against $5$--$14\%$ on Countdown in three of four models. The exception is Gemma on Countdown.

\noindent\textbf{C2: The tokens GRPO picks fix more errors than the base's own options} \mbox{(\S\ref{sec:choices}).} We call the points where the greedy answers of the base and GRPO differ forks, and compare GRPO's token there with two base options: the base's best other token and the token of a correct base answer. Under one shared recipe, GRPO's tokens at the first ten forks fix $85$--$88\%$ of the questions the base gets wrong and GRPO gets right, against $34$--$52\%$ for the best other token, and over the first five forks they also beat a correct base answer. The forks depend on the training setup: without the KL penalty there are about five times as many, and GRPO's tokens there do no better than a correct base answer.

\noindent\textbf{C3: Fine-tuning on the base's correct answers gains less and changes the model differently} \mbox{(\S\ref{sec:rft}).} On GSM8K, RFT gains about a fifth as much as GRPO or less, and differs from it at every level. In the weights, its change does not point along GRPO's first step from the base, and for a change of the same size it moves the output $11$ to $19$ times less. At the token level, RFT makes the same choices as training on the base's most common answers without a verifier.

\noindent\textbf{C4: The base often already has the skill} \mbox{(\S\ref{sec:reweight}, \S\ref{sec:shapes}).} GRPO's correct answers are mostly answers the base already gives. In Gemma, GRPO mostly changes one confident opening token (\emph{Okay}$\to$\emph{Let}), which switches the answer from a short markdown style to a more accurate \LaTeX{} solution the base already writes. Forcing ``Let'' alone gives $82\%$ of the gain. In Qwen and Llama, GRPO changes many uncertain choices throughout the answer.

\section{Related Work}
\label{sec:related}

\paragraph{RL as reweighting of the base.} RL-trained models do not exceed their bases at large pass@$k$~\citep{yue2025limit, wu2025invisibleleash}, and \citet{ni2025grpotranscend} describe GRPO as a conservative reweighting of the base distribution, in line with the bias of on-policy RL toward solutions close in KL to the base~\citep{shenfeld2025razor}. On-policy distillation reweights features of a crosscoder, a sparse dictionary trained on both models, that the student already has~\citep{yu2026opdcrosscoders}, though standard crosscoders can misattribute shared concepts as unique to the fine-tuned model~\citep{lindsey2024crosscoders, minder2025crosscoders}. Alignment tuning shifts the base at only a few tokens~\citep{lin2024urial}, so that an aligned model writing only the tokens where the base is uncertain aligns the base~\citep{fei2024nudging}.

\paragraph{Forking tokens, injection and gating.} RLVR mainly adjusts the base's high-entropy tokens~\citep{wang2025entropy}, and inserting a small fraction of RL-sampled tokens into base generations progressively recovers the RL gain~\citep{sparse_but_critical2026}. In $14$--$32$B reasoning models on AIME, \citet{huang2026beyondmagnitude} replace base tokens with RL-sampled ones where base entropy exceeds a threshold, compare with random positions, and find that the signed change in log-probability locates the gain with fewer replacements than entropy. Concurrently, \citet{cantarero2026policyshift} splice base logits into the RL policy at entropy-gated positions against a random-position control, the reverse of our gate. None of these works compares the location statistics with a random weight change of the same size, or RL's token with the base's best other token and with the token of a correct base answer. We do both, as calibrations of model diffs do~\citep{chen2026sftsignature}, and Appendix~\ref{app:concurrent} discusses concurrent work. Several works locate RL's effect in the first response tokens~\citep{wei2026reshaping, wang2026cue, sinii2025small}, and RL on only the opening of the response beats RL on all tokens~\citep{sun2025wellbegun}, although the first-token distribution is only weakly related to correctness across models~\citep{kim2026reft}.

\paragraph{Rejection sampling versus RL.} Prior work disagrees on how close rejection sampling comes to RL, and compares them mainly by accuracy. Iterated online rejection sampling performs comparably to PPO~\citep{havrilla2024teaching}, and \citet{xiong2025raft} find that RAFT++ nearly matches GRPO, attributing GRPO's edge to discarding prompts whose samples are all wrong and to the entropy collapse of positive-only training. In the same Qwen setup as ours, GRPO and RFT change token entropy in opposite directions~\citep{rath2026passk}. Unlike training on correct samples only, critic-free RL shifts credit from template to reasoning tokens~\citep{cheng2026cancellation}, and rejection sampling and GRPO ascend different transforms of the probability of a correct answer~\citep{davis2025objective}. On GSM8K, on-policy filtered fine-tuning at GRPO's rollout budget comes within $3$ to $5$ points of GRPO, but on Countdown with Qwen2.5-1.5B it trails by $6$ to $18$ points~\citep{samineni2025rlname}, and fine-tuning matched in rollout budget generalises about as well as RL~\citep{hou2026sftdata}. We add weight- and token-level comparisons against both RFT and verifier-free self-distillation.

\paragraph{Early dynamics and steering.} The rank-1 part of RLVR's weight update recovers nearly all of the gain~\citep{cai2025predictability} and can be extrapolated from early training~\citep{rank1trajectories2026, wang2026linear}, and RL moves a model toward a mode it already has~\citep{zhu2026thinkingleakage}. The update avoids the principal directions of the weights~\citep{pathnottaken2025}. Trained steering vectors reproduce most RLVR gains~\citep{sinii2025small, cai2026learningtosteer}, and the consistency of activation differences predicts steerability~\citep{braun2025steering, robertson2026rank1steering}.

\section{Setup}
\label{sec:setup}

\paragraph{Tasks and training.} We study two tasks.\footnote{Code, models, samples and analysis outputs will be released.} On GSM8K~\citep{cobbe2021gsm8k}, Qwen, Gemma and Llama are trained on the training problems and evaluated on $869$ of the $1{,}209$ questions of GSM8K-Platinum~\citep{vendrow2025gsm8kplatinum} \mbox{(Appendix~\ref{app:training})}. Countdown~\citep{gandhi2024sos, pan2025tinyzero} asks for an arithmetic expression that combines three or four given numbers into a target, and there we also train Qwen2.5-3B-Instruct (Qwen-3B, with Qwen called Qwen-1.5B). Each model is trained with Group Relative Policy Optimization (GRPO)~\citep{shao2024deepseekmath} for one epoch. On GSM8K, Qwen trains without a KL penalty. Gemma collapsed at Qwen's settings, so Gemma and Llama train at half its learning rate with a KL penalty, and Llama also gets a format reward. A control run of Qwen in Gemma's and Llama's setting shows that its many small changes come from the setup \mbox{(\S\ref{sec:choices})}. On Countdown all four models share one recipe (Appendices~\ref{app:training} and~\ref{app:countdown}). As training without RL we use \emph{rejection-sampling fine-tuning} (RFT)~\mbox{\citep{yuan2023scaling, zelikman2022star}}, which fine-tunes the base on its own correct samples. RFT is matched to GRPO in training questions (Appendix~\ref{app:rft_tokens}).

\paragraph{Draws and scoring.} Unless stated otherwise, each condition samples $20$ responses to each of the $869$ GSM8K-Platinum questions ($T{=}0.7$, top-$p$ $0.9$) with the chat template and the training system prompt, which asks for the answer after ``\texttt{\#\#\#\#}''. The training \emph{reward rule} reads the first ``\texttt{\#\#\#\#}'' followed by a number, else the last number. The \emph{protocol scorer} reads the last ``\texttt{\#\#\#\#}'', boxed answer or ``the answer is'', else the last number. Appendix~\ref{app:scoring} lists each analysis's scorer and GRPO's gains under four scorers. A question is \emph{fixed} when its majority answer is wrong under the base and right after tuning, and \emph{broken} in the reverse case. A condition's \emph{share of the gain} is $(\text{condition} - \text{base})/(\text{GRPO} - \text{base})$ on one evaluation set.

\paragraph{Forks and injection.} A \emph{fork}, a term we borrow from forking tokens~\citep{bigelow2024forking, wang2025entropy}, is a position where the greedy decodes of the base and GRPO differ. \emph{Injection} forces GRPO's token at the first fork and lets the base continue greedily, which reveals the next fork, and repeating the injection gives \emph{the first $k$ forks}. A question is \emph{correctable} when, under greedy decoding, the base's answer is wrong and GRPO's is right. A \emph{fix rate} is the share of correctable questions that forcing makes right. The \emph{best alternative token} at a fork is the highest-ranked token in the base's top three that is neither the base's argmax nor GRPO's token. The next forks after it are found by the same rule on its own continuation. Single-fork analyses use the \emph{injection sets} of correctable questions and base-right questions (Appendix~\ref{app:forks}).

\paragraph{Location and the gate.} The \emph{location} of an update is the $10\%$ of positions in GRPO's correct answers where the base's and GRPO's next-token distributions differ most (by KL). The \emph{location test} asks how well base entropy finds these positions, scored by AUC. The \emph{gate}, following \citet{huang2026beyondmagnitude}, has the base and GRPO write one answer together. At each step, GRPO picks the next token if the base is uncertain (entropy in the top $20\%$ of the base's entropy on its own answers), and the base picks it otherwise, so GRPO writes $17$--$20\%$ of the tokens. As a control, \emph{random positions} give GRPO the same share of tokens at random (Appendix~\ref{app:lockstep}).

\paragraph{Comparisons without RL.} For answers we compare with a \emph{second base draw} with seed $1042$ (Appendix~\ref{app:controls}). For where the output changes we compare with a \emph{random weight change}, Gaussian noise with the norm of GRPO's update to each weight matrix. Noise of this size moves the next-token distribution far less than GRPO does, as measurements of RLVR updates against random directions of the same size predict~\citep{shiromani2026leverage}, so we scale it up, by a factor of $30$ or $100$, or until its KL matches GRPO's. Each result states which scaling it uses (Appendix~\ref{app:random}). The \emph{first gradient step} is the gradient of GRPO's loss at the base's weights, computed but never applied. We compute it from the base's own answers to $256$ training questions, $8$ per question, scored with the training reward and with advantages normalised within each question. As a control we recompute it with the advantages shuffled among each question's answers, $20$ times for the fork test of \mbox{Section~\ref{sec:shapes}} and $1{,}000$ times for the weight test of \mbox{Section~\ref{sec:rft}.}

\paragraph{Shifts, steering and features.} GRPO's \emph{shift} at a fork is the difference between GRPO's and the base's late-layer residual states there. \emph{Shift consistency} is the mean cosine between each question's shift and the mean shift over questions. The mean shift comes from the even-indexed half of an injection set and the cosines from the odd-indexed half. Steering adds a mean difference of residual states at every position of one layer~\mbox{\citep{turner2023steering, rimsky2024caa}}, with layer and strength chosen on held-out training questions (Appendix~\ref{app:steering}). Features come from sparse autoencoders and a crosscoder (Appendix~\ref{app:features}).

\section{GRPO Reweights the Base's Answers}
\label{sec:reweight}

\begin{table}[t]
\centering
\small
\setlength{\tabcolsep}{4pt}
\begin{tabular}{lrrrr}
\toprule
\textbf{Qwen condition} & \textbf{Fixes} & \textbf{Breaks} & \textbf{Novel} & \textbf{Settled} \\
\midrule
Base & & & & 0.35 \\
Second base draw & 23 & 30 & 0.074 & 0.37 \\
Base at $T{=}0.1$ & 21 & 75 & 0.050 & 0.68 \\
Self-distillation & 26 & 60 & 0.071 & 0.43 \\
\textbf{GRPO} & \textbf{85} & \textbf{25} & \textbf{0.075} & \textbf{0.62} \\
GRPO, flipped reward & 66 & 85 & 0.176 & 0.39 \\
\bottomrule
\end{tabular}
\caption{Qwen under GRPO and changes without RL (reward rule, $20 \times 869$). Novel is the share of answers the base never gave, settled the share of questions at accuracy $0$ or $1$.}
\label{tab:reweight}
\end{table}

With GRPO on GSM8K, sample accuracy rises by $11$ to $13$ points (Table~\ref{tab:controls}). Does this gain come from new answers or from answers the base already gives? A common reading is that RL selects, making answers the base can already produce more likely~\citep{yue2025limit, ni2025grpotranscend}. We compare GRPO with a second draw of base samples, which shows how much answers change by resampling alone. In Qwen GRPO fixes $85$ questions (a wrong majority answer becomes right) and breaks $25$, against $23$ and $30$ for the second draw, and it gives answers the base never gave as rarely as the draw does (Table~\ref{tab:reweight}). In Gemma and Llama it also fixes three to five times as many as a second draw (Appendix~\ref{app:controls}). GRPO thus mostly makes answers the base already gives more likely, rather than producing new ones.

Simpler ways of sharpening the base's answers fix fewer questions than GRPO and break more (Table~\ref{tab:reweight}). Lowering the temperature to $0.1$ sharpens every token~\citep{huang2025sharpening}, but it fixes only $21$ questions and breaks $75$. Sampling whole answers in proportion to a power of their probability is different, and~\citet{karan2025sampling} find that it nearly matches GRPO \citep[see also][]{talwar2026powersampling}. Self-distillation on the base's majority answers fixes about as many questions as a second base draw and breaks twice as many. GRPO can learn from noisy and even random rewards~\mbox{\citep{rad2026ratefate, shao2025spurious}}. With $40\%$ of reward labels flipped, our GRPO still fixes $66$ questions but breaks $85$.

We also count answers the base never gave in its own samples. In Qwen and Llama, GRPO gives such answers about as often as a second base draw ($7.5\%$ against $7.4\%$ and $17.0\%$ against $18.5\%$ of samples). Gemma gives them more often ($22.6\%$ against $12.8\%$), but mostly wrong ones: $18.9\%$ of its samples are new wrong answers and $3.6\%$ new correct ones (Appendix~\ref{app:controls}). On Countdown we measure the same at the level of tasks, as the share of GRPO's gain that comes from tasks the base never solved in $296$ samples. On four-number tasks this share is small in the Qwen models but $38\%$ in Llama and $61\%$ in Gemma. The base fails these tasks mostly on format rather than arithmetic and solves them in about $0.5\%$ of samples, so many show no success in $296$ samples by chance (Appendix~\ref{app:countdown}).

\section{The Base Largely Predicts the Location of Updates}
\label{sec:location}

Where in an answer does GRPO change the output, and is that where its gain comes from? The largest changes are at positions where the base is uncertain, as \citet{wang2025entropy} report for RLVR. Base entropy finds the top $10\%$ of positions by KL with AUC $0.85$--$0.95$, where $0.5$ is chance and $1$ a perfect ranking.

When we add random noise of the same size as GRPO's update to the base's weights, base entropy predicts where the noise changes the output at least as well, with AUC $0.92$--$0.97$, and $0.89$--$0.97$ at $30$ and $100$ times that size (Figure~\ref{fig:forks}a). That entropy predicts the noise as well is expected, because a small weight change moves the output most where the next-token distribution is flat. \citet{cantarero2026policyshift} note that much of this concentration follows by construction, and \citet{sparse_but_critical2026} find that even supervised fine-tuning's changes concentrate there. The reason is a standard expansion: for a small shift $\delta$ of the logits, the KL from the base's next-token distribution $p$ is about $\tfrac{1}{2}\mathrm{Var}_{p}(\delta)$, which is near zero wherever the base puts almost all of its probability on one token. Base entropy therefore predicts where any small update changes the output, and only a comparison with a random change of the same size can show what is specific to GRPO.\ Beyond the shared preference for uncertain positions, GRPO and the noise change the output at different places (Appendix~\ref{app:random}). GRPO's change also has a shape specific to each model (Table~\ref{tab:structured_null}, Appendix~\ref{app:random}).

We also test whether uncertainty alone draws GRPO's change. At seven positions in the three models, we add a fixed bonus to the logit of one token, so that the base becomes uncertain there, keep the bonus during training and retrain GRPO \mbox{(Appendix~\ref{app:causal})}. Where the choice does not affect the training reward, GRPO mostly does not respond to the added uncertainty. In five such cases it changes the output at most $1.2$ times as much as a random weight change of the same size, so uncertainty alone does not draw GRPO's change. The exception is Gemma's ``Final'' at the first blank line, which starts an early ``Final Answer'' that costs $12$ points only under the evaluation scorer. GRPO raises its probability from $0.48$ to $1.00$ under the training reward, which does not penalise it, and under a penalising reward leaves it near the base at $0.39$, avoiding the penalty by moving the blank line later. In Llama, a bonus on the answer marker ``\texttt{\#\#\#\#}'' at a blank line makes the base answer early and lowers the training reward. GRPO then no longer writes a number right after the ``\texttt{\#\#\#\#}'', so the reward rule skips this early marker.

To find where the gain comes from, we use the gate, which gives the base GRPO's tokens only at its uncertain positions (Section~\ref{sec:setup}). Pooled over sampling sets, the gate recovers $67$--$85\%$ of GRPO's sampled gain in the three models, against $25$--$38\%$ when GRPO's tokens are taken at as many random positions (Figure~\ref{fig:forks}b). Paired over the same questions, the gate's accuracy exceeds that at random positions by $6.5$ points in Qwen, $6.1$ in Llama and $3.2$ in Gemma, each $95\%$ bootstrap interval above zero (Table~\ref{tab:runnerup}). The gain depends on the tokens GRPO picks at these positions, not only on the positions. If we keep the positions where GRPO departs from the base's top token but put another of the base's top tokens there, accuracy falls to the base's level or below in all three models. If we put the base's own top token there, less than half of the gain returns \mbox{(Table~\ref{tab:runnerup}).}

\begin{table}[t]
\centering
\footnotesize
\setlength{\tabcolsep}{2.5pt}
\begin{tabular}{@{}lrrrr@{}}
\toprule
& \textbf{Qwen} & \textbf{Qwen, KL} & \textbf{Llama} & \textbf{Gemma} \\
\midrule
Base accuracy (\%) & $75.0$ & $75.0$ & $46.8$ & $54.1$ \\
\multicolumn{5}{@{}l}{\textit{Gain over the base (points)}} \\
\quad GRPO & $5.4$ & $2.8$ & $14.3$ & $9.4$ \\
\quad gate & $8.1$ & $4.3$ & $11.3$ & $4.5$ \\
\quad random & $1.6$ & $-0.3$ & $5.1$ & $1.3$ \\
\quad base's top token & $1.1$ & $1.1$ & $4.3$ & $-1.9$ \\
\quad second token & $-4.4$ & $-2.3$ & $4.1$ & $-1.8$ \\
\quad other top token & $-7.4$ & $-8.9$ & $-1.4$ & $-3.0$ \\
\multicolumn{5}{@{}l}{\textit{Departs from top token (\%)}} \\
\quad base & $24.3$ & $24.3$ & $29.3$ & $14.1$ \\
\quad gate & $34.1$ & $24.6$ & $35.2$ & $21.3$ \\
\multicolumn{5}{@{}l}{\textit{GRPO's departures to the base's second token (\%)}} \\
\quad gate & $41.8$ & $50.5$ & $73.2$ & $39.6$ \\
\bottomrule
\end{tabular}
\caption{Gain over the base (points, standard errors $1.4$--$1.9$) on $400$ questions $\times\,2$ samples when GRPO's token at uncertain positions is kept or replaced. Departs is the share of these positions that leave the base's top token.}
\label{tab:runnerup}
\end{table}

We repeat the gate on Countdown, where GRPO gains far more ($61$ to $75$ points on three-number tasks, Table~\ref{tab:cd_main}). In Qwen-1.5B, Qwen-3B and Llama, GRPO's tokens at the base's uncertain positions again recover most of the gain ($52$--$92\%$, against $5$--$14\%$ at random positions). Gemma is the exception, as there the base's uncertain positions recover no more of the gain than random ones ($19\%$ against $18\%$, also in a rerun).

\begin{table}[t]
\centering
\small
\setlength{\tabcolsep}{4pt}
\begin{tabular}{@{}lrrrrr@{}}
\toprule
& \multicolumn{3}{c}{\textbf{Accuracy (\%)}} & \multicolumn{2}{c}{\textbf{Share of gain (\%)}} \\
\cmidrule(lr){2-4}\cmidrule(l){5-6}
& base & GRPO & RFT & gate & random \\
\midrule
Qwen-1.5B & $10.1$ & $85.4$ & $26.3$ & $92$ & $13$ \\
Qwen-3B & $27.5$ & $88.1$ & $38.0$ & $52$ & $5$ \\
Llama & $2.3$ & $75.4$ & $24.3$ & $73$ & $14$ \\
Gemma & $2.5$ & $75.7$ & $16.3$ & $19$ & $18$ \\
\bottomrule
\end{tabular}
\caption{Three-number Countdown tasks: accuracy and share of GRPO's gain recovered.}
\label{tab:cd_main}
\end{table}

Our gate chooses its positions by the base's entropy. \citet{huang2026beyondmagnitude} use a different gate, which chooses the positions where GRPO differs most from the base, measured either by the KL between the two models or by how much GRPO lowers the probability of the base's token. Unlike entropy, these scores need the trained model, so they show how much of the gain lies where GRPO acts, not how much of it the base can predict. At equal shares of positions their gate recovers $13$--$34$ points more of Qwen's gain than ours, though entropy alone already recovers $55$--$84\%$ of it (Table~\ref{tab:gate_scores}). In Llama their log-probability gate recovers $86$--$98\%$ at every share against $3$--$64\%$ for entropy, and in Gemma on Countdown both gates recover all of the gain (Appendix~\ref{app:countdown}). In these two cases much of the gain lies where the base is fairly certain.

Earlier work also reads another property as a sign of RL. GRPO's new tokens usually rank high under the base~\citep{sparse_but_critical2026}, but so do those of random weight changes up to a KL of about $0.1$ in every model, so high base rank is not specific to RL either (Table~\ref{tab:kl_sweep}).

\section{What GRPO Selects}
\label{sec:choices}

Section~\ref{sec:location} showed that the base largely decides where GRPO changes the output. We now ask whether GRPO also picks a better token there than the base could pick itself. On the questions the base gets wrong and GRPO gets right, we follow the base's greedy answer, replace its token with GRPO's at the first $k$ forks and count how often the answer becomes correct. As comparisons we take the base's best alternative token at each fork, and the tokens of a correct answer the base itself sampled, a strong comparison because that answer is known to be right.

With GRPO's tokens at the first ten forks, $85$--$88\%$ of these questions become correct in all three models, each trained with the KL penalty, against $34$--$52\%$ with the base's best alternative token. Against the best alternative the difference is significant in every run (exact McNemar test on the same questions, $p \le 0.0004$). Against the tokens of a correct base answer, GRPO's tokens are ahead over the first five forks in Gemma and Llama ($p = 0.05$ and $0.02$) but not in Qwen ($p = 0.14$), and level over ten forks in all three (Tables~\ref{tab:fork_controls} and~\ref{tab:kl}). Where a second GRPO seed also departs from the base, it picks the same token as the first in about nine of ten cases in Gemma and Llama, more often than the base's own ranking predicts (Appendix~\ref{app:seeds}).

Qwen without the KL penalty, also trained at twice the learning rate, departs from the base at about $21$ forks per answer, against $4$ with it. Its tokens still beat the base's best alternative, but only match the tokens of a correct base answer (Figure~\ref{fig:forks}c and Table~\ref{tab:kl}). Gemma trained without the penalty behaves the same way, with about $40$ forks instead of $7$ (Table~\ref{tab:kl}).

In all three models GRPO replaces a token that restates the question (``find out \emph{how} many'', ``\emph{To} find'', ``\emph{Okay}, let's'') with one that names a target or a first step (``find \emph{the} number'', ``\emph{determine}'', ``\emph{Step} 1'', ``\emph{Let} $x$ be'', Table~\ref{tab:semantics}). Pushing the base toward these words at its uncertain positions recovers about half of the gain in Qwen and Gemma and none in Llama, whose most frequent change, \emph{To}$\to$\emph{Step}, is at the confident first token, where the push does not act \mbox{(Appendix~\ref{app:negative}).}

\begin{table}[t]
\centering
\small
\setlength{\tabcolsep}{5pt}
\begin{tabular}{@{}lll@{}}
\toprule
& \textbf{Base $\to$ GRPO (count)} & \textbf{Promoted} \\
\midrule
Qwen & \textit{how} $\to$ \textit{the} ($87$) & \textit{Determine} \\
& \textit{find} $\to$ \textit{determine} ($70$) & \\
\midrule
Llama & \textit{To} $\to$ \textit{Step} ($271$) & \textit{Step} \\
& \textit{find} $\to$ \textit{solve} ($11$) & \\
\midrule
Gemma & \textit{Okay} $\to$ \textit{Let} ($233$) & \textit{Let} \\
\bottomrule
\end{tabular}
\caption{Most frequent base $\to$ GRPO pairs at the first fork, and the token the mean shift there raises most.}
\label{tab:semantics}
\end{table}

\begin{table}[t]
\centering
\small
\setlength{\tabcolsep}{3pt}
\resizebox{\columnwidth}{!}{%
\begin{tabular}{@{}lrrr@{}}
\toprule
& \textbf{Qwen} & \textbf{Gemma} & \textbf{Llama} \\
\midrule
Gain (points), GRPO / RFT & $8.5$ / $1.9$ & $12.4$ / $0.5$ & $13.1$ / $2.4$ \\
\multicolumn{4}{@{}l}{\textit{Weights}} \\
\quad norm of change, RFT $\div$ GRPO & $1.3$ & $2.2$ & $2.6$ \\
\quad KL per squared norm, GRPO $\div$ RFT & $13$ & $11$ & $19$ \\
\quad first-step test $p$, GRPO / RFT & $.002$ / $.13$ & $.001$ / $.52$ & $.008$ / $.54$ \\
\multicolumn{4}{@{}l}{\textit{Tokens where the tuned model departs}} \\
\quad RFT's token = self-distillation's & $.96$ & $.81$ & -- \\
\quad RFT's token = GRPO's & $.68$ & $.74$ & $.74$ \\
\bottomrule
\end{tabular}}
\caption{GRPO against RFT on GSM8K. Gains on $20 \times 869$ samples, Qwen's on the $1{,}738$ gate samples. A small first-step $p$ means that the weight change follows GRPO's first gradient step more closely than chance. The last two rows show how often two models choose the same token where both leave the base's top token (Appendix~\ref{app:rft_tokens}).}
\label{tab:levels}
\end{table}

\section{GRPO Against Training Without RL}
\label{sec:rft}

To see what GRPO adds beyond imitating the base's successes, we compare it with one round of RFT, which fine-tunes the base on its own correct answers (Section~\ref{sec:setup}). On GSM8K it reaches about a fifth of GRPO's gain or less (Table~\ref{tab:rft}), and on Countdown at most a third (Table~\ref{tab:cd_main}). Only in Qwen is RFT's gain large enough to tell where in the answer it lies, and there the gate places most of it at the base's uncertain positions, though with wide uncertainty (Appendix~\ref{app:rft_tokens}).

Rejection sampling comes closer to RL when it is repeated over many rounds, as in RAFT~\citep{xiong2025raft} and Expert Iteration~\citep{havrilla2024teaching}. Three such rounds in Qwen gain only $0.6$ points against GRPO's $10.9$ on $20 \times 869$ samples and break more questions than they fix ($57$ against $26$, Appendix~\ref{app:rft_tokens}).

GRPO's change differs from RFT's at every level we measure (\mbox{Table~\ref{tab:levels}}). The norm of RFT's weight change is $1.3$ to $2.6$ times that of GRPO's, yet it changes the next-token distribution less, measured as KL from the base. Per unit of squared norm, GRPO's KL is $11$ to $19$ times larger. We also test whether a run's weight change carries the reward. At the start of training, the reward pushes the weights in one direction, GRPO's first gradient step, which makes the base's correct answers more likely and its wrong answers less likely. If a run learned from the reward, its final weight change should point roughly in this direction. To judge what counts as roughly, we recompute the step $1{,}000$ times after shuffling which of each question's answers count as correct. These steps use the same questions and answers but no real reward. Every GRPO run's change points closer to the real step than to at least $99\%$ of the shuffled ones. No RFT run's change does, although RFT is trained on the same questions. In Qwen the gap shrinks as more reward labels are flipped, as \citet{rad2026ratefate} predict \mbox{(Appendix~\ref{app:forensics})}. On Countdown it holds in Qwen-1.5B but not in Qwen-3B \mbox{(Appendix~\ref{app:countdown}).}

At the token level, RFT changes the base's top token at uncertain positions less often than GRPO, under a third as often in Qwen, two thirds as often in Llama and four fifths as often in Gemma (Table~\ref{tab:rft}). To see whether RFT's choices come from the verifier, we compare it with self-distillation, which trains on the base's most common answers without checking them. Where both change the base's top token, RFT and self-distillation pick the same token about as often as two GRPO seeds agree ($96\%$ in Qwen, $81\%$ in Gemma), while RFT and GRPO agree less often (Table~\ref{tab:levels}). RFT thus behaves like self-imitation, and GRPO adds a direction set by the reward.

\section{Why the Shapes Differ}
\label{sec:shapes}

GRPO's change sits mostly at one confident token in Gemma and is spread over many tokens in Llama and Qwen. In Gemma, the base opens $97\%$ of its samples with ``Okay'', and GRPO opens $96\%$ with ``Let''. Past its opening sentence Gemma's base is rarely uncertain. The gate acts only at uncertain positions, so it recovers just $67\%$ of Gemma's gain, while adding GRPO's first token recovers all of it ($103\%$, Figure~\ref{fig:forks}b). The two openings start two styles the base already writes, a short markdown answer ending in \texttt{\#\#\#\#} and a longer \LaTeX{} solution ending in a boxed answer, and the second is the more accurate one. On the injection sets, forcing ``Let'' as the first token accounts for $82\%$ of Gemma's sampled gain, against $9\%$ in Qwen. \citet{zhao2025echo} report the same pattern in models trained from scratch, where RL settles on one output format seen in pretraining.

In Llama and Qwen, GRPO changes many tokens at uncertain positions throughout the answer. Llama's forks sit mostly at its confident first token (\emph{To}$\to$\emph{Step} at $271$ of $305$ forks), but this opening carries only about a fifth of its gain (Appendix~\ref{app:steering}). Qwen's forks lie a median of one to two tokens into the solution. Part of Qwen's gain comes from one global direction, GRPO's mean activation shift over all positions. Added to the base at every position, it closes about half of the accuracy gap to GRPO (Appendix~\ref{app:features}). Qwen trained with the KL penalty also does not concentrate its change at one opening token (Table~\ref{tab:kl}).

Why does GRPO pick these tokens? Under softmax policy gradient a token's logit changes by its probability times its advantage \citep{mei2020softmax, cui2025entropy}. A token the base already samples sometimes, and that is rewarded on many questions, therefore gains probability from the very first update. We compute the first step from the base's own rollouts on the training questions and check at each fork whether it raises GRPO's token over the base's (Section~\ref{sec:setup}). The first step raises GRPO's token at $88$--$99\%$ of the forks in all three models, far more often than random directions do. In Gemma this agreement rests on essentially one token change, since $233$ of its $239$ forks are the same \emph{Okay}$\to$\emph{Let} transition. Only in Llama does the real step beat steps computed with shuffled rewards. In Gemma and Qwen it does not ($p = 0.19$ and $0.14$ over $20$ shuffles, which also often raise GRPO's token), so there part of the effect does not depend on which answers were rewarded.

One steering vector reproduces GRPO best when GRPO's activation shift at the forks is similar across questions~\citep{braun2025steering}. The shift is most consistent in Gemma, less in Llama and least in Qwen (Table~\ref{tab:steering}). One steering vector recovers $55$--$60\%$ of the sampled gain in Gemma. In Llama it recovers no more than a second base draw. In Qwen it recovers $35$--$37\%$ (Appendix~\ref{app:steering}). Features shared by both models, added to the base at the fork~\citep{yu2026opdcrosscoders, shi2026rlgeneralize}, reproduce GRPO's choice and most of its gain in Gemma but only part of the choice in Qwen (Appendix~\ref{app:features}).

\section{Conclusion}
\label{sec:conclusion}

We asked whether RL teaches a model where a solution needs a different choice, which choice to make there, or both. Where the output changes is largely set by the base, since random weight changes of GRPO's size also act where the base is uncertain. Which token is chosen comes from RL: GRPO's tokens fix far more errors than the base's own alternatives, and fine-tuning on the base's correct answers gains at most a third as much. Often the base already has the skill, as in Gemma, where one opening word switches to a more accurate style the base already writes. Claims about what RL learns therefore need matched non-RL comparisons.

\clearpage
\section*{Limitations}

\paragraph{Model size.} The mechanistic evidence comes from three instruction-tuned models of $1$--$1.5$B parameters, and Countdown adds Qwen2.5-3B. At 3B and 7B on MATH the gains are small ($2.2$ to $2.3$ points at 3B, $0.5$ at 7B), in line with published gains of on-policy RL from these checkpoints~\citep{fang2025serl, cagatan2026cfpo, yan2025luffy, shao2025spurious}, so there we report only accuracy, answer-level reweighting and fork consistency (Appendix~\ref{app:scale}). Most of the works we compare with study larger models on AIME and MATH, and whether our results hold for larger models with large gains is open.

\paragraph{Causal test.} The causal test in Section~\ref{sec:location} has one run per position, and vLLM sampling makes runs non-deterministic, so a single run cannot separate the effect of the bias from run-to-run variation. All runs use the KL penalty, and without it GRPO may also change positions whose choice does not matter. No forced token we found raises accuracy, so the test cannot show GRPO choosing a better option at an uncertain position. It also does not explain why GRPO makes Gemma's ``Final'' certain where the base is undecided (Appendix~\ref{app:causal}).

\paragraph{Recipes.} The three models are trained with different recipes, and in most analyses Qwen is trained without the KL penalty and at twice the learning rate (Section~\ref{sec:setup}). Differences between models may therefore come from the recipe as well as from the base model. Only Qwen and Gemma have one run each with the other recipe (Appendix~\ref{app:training}), and the recipe changes how many choices GRPO makes and how much of the gain sits at uncertain positions. We therefore compare models only through comparisons within each model and through ratios, not through raw effect sizes.

\paragraph{Benchmarks.} We study grade-school math (GSM8K-Platinum) and Countdown, and use MATH only in the scale runs. We make no claim about code, logic or open-ended generation. On harder problems such as AIME, post-training can raise the large-$k$ ceiling above the base's~\citep{li2026beyondcompression}, so our results may not hold there. Both benchmarks are public and may appear in pretraining data, although two memorisation tests find no advantage on either (Appendix~\ref{app:scoring}).

\paragraph{The gate.} The gate shares are noisy. A single set of $800$ samples gives shares that vary by $30$ to $60$ points, and we pool $1{,}200$ to $2{,}000$ samples per model (Appendix~\ref{app:lockstep}). The result also depends on the entropy quantile, since a stricter $10\%$ gate recovers less of the gain in all three models. We compare our gate with the gates of \citet{huang2026beyondmagnitude} only in Qwen and Llama (Table~\ref{tab:gate_scores}).

\paragraph{Greedy forks.} The fork analyses use greedy decodes. Under sampling the first fork carries most of the gain only in Gemma, so in Qwen and Llama the fork results describe the greedy answer, while the sampled gain is spread over later choices.

\paragraph{Training without RL.} Our main RFT is one offline round on one correct answer per question, and it sees far fewer samples than GRPO (Appendix~\ref{app:rft_tokens}). Iterated online rejection sampling comes closer to RL~\citep{xiong2025raft, havrilla2024teaching}, and we ran it only in Qwen, with a recipe set for GRPO. On GSM8K, on-policy filtered fine-tuning matched to GRPO in rollouts comes within a few points of it~\citep{samineni2025rlname}, and we do not test that setting. RFT's gain is too small to locate in Gemma and Llama, so there the comparison rests on accuracy and on which choices change.

\paragraph{Feature-level evidence.} The feature analyses cannot show whether GRPO creates new features. Llama has none, because no public SAE reconstructs its states well. Qwen's SAE covers a single layer. Gemma's crosscoder explains only $43$--$54\%$ of the variance at its deepest layers and $96\%$ of its latents are dead, and crosscoder objectives can mark concepts shared by both models as model-specific~\citep{minder2025crosscoders}. A crosscoder built to isolate model-specific features~\citep{shportko2026tooluse} would test this more directly.

\section*{Ethical Considerations}

\paragraph{Risks.} We present an interpretability study of publicly released models on public mathematical-reasoning benchmarks. We introduce no new capabilities, release no model weights beyond fine-tuned research checkpoints of public models, and collect no human data.

\paragraph{Artifacts and licences.} GSM8K and MATH are released under the MIT licence, and GSM8K-Platinum inherits GSM8K's licence with its re-annotations under CC BY-SA 4.0. Qwen2.5-1.5B, Qwen2.5-1.5B-Instruct, Qwen2.5-7B-Instruct and Qwen3-1.7B are used under Apache-2.0, Qwen2.5-3B and Qwen2.5-3B-Instruct under the Qwen Research Licence, Gemma-3-1B-IT under the Gemma Terms of Use and Llama-3.2-1B-Instruct under the Llama 3.2 Community Licence, all of which permit research use. The sparse autoencoder is a community release on the Hugging Face Hub, used for research only. Code, samples and analysis outputs will be released for research use.

\paragraph{Data.} The benchmarks are English mathematical word problems and Countdown arithmetic puzzles with no personal or offensive content. No annotators or study participants were involved, and the LLM judge used for answer scoring is a public model (Qwen3.8-27B, 4-bit) run locally.

\paragraph{Compute.} Training and sampling used about $500$ GPU-hours on A100-class, H200, H100 and RTX 3090 GPUs.

\paragraph{Use of large language models.} Claude (Anthropic) was used as a coding and editing assistant for experiment scripts, analysis code, figure and table formatting and text editing. All scientific claims, experimental decisions and reported numbers are the authors' responsibility and were checked by the authors.

\clearpage
\bibliography{references}

\clearpage
\appendix
\raggedbottom
\makeatletter
\setlength{\@fptop}{0pt}
\setlength{\@fpsep}{14pt plus 2pt}
\setlength{\@fpbot}{0pt plus 1fil}
\makeatother
\renewcommand{\topfraction}{0.9}
\renewcommand{\bottomfraction}{0.8}
\renewcommand{\textfraction}{0.07}
\renewcommand{\floatpagefraction}{0.8}
\setcounter{topnumber}{3}
\setcounter{totalnumber}{4}
\section{Training and Evaluation}
\label{app:train_eval}

\subsection{Training Details}
\label{app:training}

All GSM8K runs use TRL's \texttt{GRPOTrainer}~\citep{vonwerra2020trl} with group-normalised advantages, vLLM~\citep{kwon2023vllm} generation and bfloat16, and differ only in learning rate, KL coefficient and Llama's format reward (Table~\ref{tab:hyperparams}). We evaluate on $869$ questions from GSM8K-Platinum. The format reward adds $0.5$ for the \texttt{\#\#\#\#} marker and $0.5$ for at least two lines that state an arithmetic expression. Gemma's first run at Qwen's settings collapsed after about $30$ steps, so Gemma uses half the learning rate with a KL coefficient of $0.05$, and Llama uses Gemma's settings without separate tuning. Qwen's second seed and its runs with flipped reward labels use Qwen's own settings, and its run with the KL penalty uses Gemma's.

\begin{table}[!htbp]
\centering
\footnotesize
\setlength{\tabcolsep}{3pt}
\begin{tabular}{@{}lrrr@{}}
\toprule
 & \textbf{Qwen} & \textbf{Gemma} & \textbf{Llama} \\
\midrule
\multicolumn{4}{@{}l}{\textit{GRPO, shared settings}} \\
Optimiser & \multicolumn{3}{r}{AdamW, cosine, $5\%$ warmup} \\
Epochs, rollouts/step & \multicolumn{3}{r}{$1$, $256$} \\
Group size $G$ & \multicolumn{3}{r}{$16$} \\
Max.\ tokens, $T$ & \multicolumn{3}{r}{$1{,}024$, $0.7$} \\
Problems, steps & \multicolumn{3}{r}{$7{,}473$, about $467$} \\
\midrule
\multicolumn{4}{@{}l}{\textit{GRPO, per model}} \\
Learning rate & $3{\times}10^{-6}$ & $1.5{\times}10^{-6}$ & $1.5{\times}10^{-6}$ \\
KL $\beta$ & $0.0$ & $0.05$ & $0.05$ \\
Format reward & no & no & yes \\
Batch, accum. & $16$, $16$ & $16$, $16$ & $4$, $64$ \\
\midrule
\multicolumn{4}{@{}l}{\textit{RFT, one round at GRPO's learning rate}} \\
Training examples & $6{,}900$ & $5{,}626$ & $6{,}793$ \\
Updates & $432$ & $352$ & $425$ \\
\bottomrule
\end{tabular}
\caption{GSM8K training settings. Llama's column is the run without the tool block.}
\label{tab:hyperparams}
\end{table}

Two single runs swap the recipe (Table~\ref{tab:kl}): Qwen at Gemma's learning rate and KL coefficient, and Gemma without the KL term. The Qwen run gives all three models one shared recipe, and Section~\mbox{\ref{sec:choices}} uses it for the fork results. The Gemma run shares $107$ of its $148$ fixes with the main run, and its gate shares come from one set of $400$ questions $\times\,2$ samples at $1{,}024$ tokens.

\begin{table}[!htbp]
\centering
\small
\setlength{\tabcolsep}{3pt}
\resizebox{\columnwidth}{!}{%
\begin{tabular}{@{}lrrrr@{}}
\toprule
 & \multicolumn{2}{c}{\textbf{Qwen}} & \multicolumn{2}{c}{\textbf{Gemma}} \\
\cmidrule(lr){2-3}\cmidrule(l){4-5}
 & \textbf{no KL} & \textbf{KL} & \textbf{no KL} & \textbf{KL} \\
\midrule
Learning rate ($10^{-6}$) & $3$ & $1.5$ & $1.5$ & $1.5$ \\
KL coefficient & $0$ & $0.05$ & $0$ & $0.05$ \\
Gain (points) & $+10.9$ & $+6.6$ & $+14.2$ & $+12.4$ \\
Majority fixed, broken & $85$, $25$ & $69$, $18$ & $148$, $43$ & $155$, $41$ \\
\multicolumn{5}{@{}l}{\textit{Gate, share of the gain (\%)}} \\
\quad top $20\%$ entropy & $84$ & $61$ & $95$ & $69$ \\
\quad top $10\%$ entropy & $63$ & $39$ & $28$ & $20$ \\
\quad random $20\%$ & $26$ & $-52$ & $35$ & $39$ \\
\multicolumn{5}{@{}l}{\textit{Forks}} \\
\quad correctable questions & $119$ & $71$ & $172$ & $161$ \\
\quad forks per answer & $21.3$ & $4.4$ & $39.6$ & $7.3$ \\
\quad first-token forks (\%) & $3.0$ & $2.0$ & -- & $97.8$ \\
\quad median fork position & $1$ & $18$ & -- & $0$ \\
\multicolumn{5}{@{}l}{\textit{First ten forks, fixed (\%)}} \\
\quad GRPO's tokens & $68.9$ & $84.5$ & $76.2$ & $87.6$ \\
\quad best alternative & $47.1$ & $52.1$ & $38.4$ & $35.4$ \\
\quad probability-matched & $45.4$ & $49.3$ & $37.2$ & $31.7$ \\
\multicolumn{5}{@{}l}{\textit{First five forks, fixed (\%)}} \\
\quad GRPO's tokens & $55.7$ & $78.9$ & $74.5$ & $85.4$ \\
\quad correct base answer & $60.0$ & $66.2$ & $78.5$ & $76.6$ \\
\multicolumn{5}{@{}l}{\textit{Location, GRPO / KL-matched noise}} \\
\quad mean KL from the base & $0.55$ & $0.017$ & -- & $0.035$ \\
\quad entropy AUC, top $10\%$ KL & $0.93$ / $0.83$ & $0.94$ / $0.94$ & -- & $0.95$ / $0.97$ \\
\quad top token changed (\%) & $36$ / $58$ & $13$ / $15$ & -- & $14$ / $14$ \\
\multicolumn{5}{@{}l}{\textit{Common-direction share}} \\
\quad at the fork & $0.46$ & $0.19$--$0.20$ & -- & $0.89$ \\
\quad elsewhere & $0.55$ & $0.21$--$0.22$ & -- & $0.09$ \\
\bottomrule
\end{tabular}}
\caption{Qwen and Gemma trained without and with the KL penalty. Most analyses use Qwen without and Gemma with the penalty. The gate shares of Qwen's KL run have a standard error of about $50$ points. Gate shares come from one $400 \times 2$ set per run. Top token changed: at the base's top $20\%$ entropy positions.}
\label{tab:kl}
\end{table}

\phantomsection\label{app:toolblock}%
Our first Llama run was trained with the tool-use block that Llama~3's chat template adds when TRL passes an empty tool list. The block asks for a JSON function call, so the base was correct in none of its training samples instead of about half, and the run gained $+9.5$ points against $+13.2$ for the reported clean run, which repeats the recipe without the block. A few Llama results still come from this run or its second seed and are marked where they appear.

\subsection{Scoring and Contamination}
\label{app:scoring}

GRPO's gain is positive under every answer scorer we tried (Table~\ref{tab:scoring}), and neither benchmark shows a memorisation advantage. Every draw uses the model's chat template and the training system prompt, except the raw Qwen run (Appendix~\ref{app:raw}). The \emph{reward rule} takes the number right after the first ``\texttt{\#\#\#\#}'', else the last number. The \emph{protocol scorer} takes the number after the last ``\texttt{\#\#\#\#}'', else the last \texttt{\textbackslash boxed\{\}}, else the number after ``the answer is'', else the last number. Qwen's full draws use the reward rule and the other analyses the protocol scorer. On the base and GRPO draws the two scorers differ by at most $0.9$ points.

\paragraph{Judge and strict extractor.} As a check on these rules, an LLM judge (Qwen3.8-27B, $4$-bit) grades each response without seeing the gold answer. It agrees with known labels on at least $99\%$ of control samples, except for Gemma GRPO's wrong answers, where it accepts $7$ of $120$. The strict extractor counts only an answer the response states as final. It lowers Qwen's majority-vote gain from $6.9$ to $2.5$ points, because some base responses end on a number that is not their answer, but GRPO still fixes more questions than a second base draw ($46$ against $26$) and breaks about as many ($24$ against $23$).

\begin{table}[!htbp]
\centering
\small
\setlength{\tabcolsep}{4pt}
\begin{tabular}{@{}lrrr@{}}
\toprule
\textbf{Gain (points)} & \textbf{Qwen} & \textbf{Gemma} & \textbf{Llama} \\
\midrule
Reward rule & $+10.9$ & $+13.0$ & $+13.2$ \\
Protocol scorer & $+10.0$ & $+12.4$ & $+13.1$ \\
LLM judge & $+7.7$ & $+13.0$ & $+7.6^{\dagger}$ \\
Strict extractor & $+7.5$ & $+12.4$ & $+10.1$ \\
\bottomrule
\end{tabular}
\caption{GRPO's gain (points) under four answer scorers. $^{\dagger}$Run with the tool block.}
\label{tab:scoring}
\end{table}

\paragraph{Contamination.} In the two tests of \citet{wu2025reasoning}, the three GSM8K models complete at most $0.1\%$ of GSM8K-Platinum questions verbatim from the first $60\%$ of their words. From the same $60\%$ they answer $6.2$--$6.9\%$ of the $432$ even-indexed questions correctly. Of Qwen's $43$ fixes among these questions, $42$ cannot be answered from $60\%$ of the prompt, and none of the $23$ questions it completes verbatim from $80\%$ of the prompt is a fix. On MATH, Qwen2.5-3B-Instruct completes the next $50$ words of $5.3\%$ of questions verbatim, and the raw 3B model of $9.4\%$. Only $2$ of its $38$ fixes are among the $102$ questions that either 3B model completes verbatim.

\FloatBarrier
\section{Reweighting and Location Controls}
\label{app:controls_all}

\subsection{Same-Base Controls and Reweighting}
\label{app:controls}

Table~\ref{tab:controls} compares GRPO with other changes to the same base. For each condition it gives sample and majority-vote accuracy, the number of questions whose majority answer it fixes or breaks, the share of answers the base never gave (novel), the share of questions answered correctly in all or none of $20$ samples (settled), and the share of questions the base solves in at least $15$ of $20$ samples that the condition breaks (lost). Flip $40\%$ is GRPO with $40\%$ of reward labels flipped. The table also includes a run from a further base, Qwen3-1.7B~\mbox{\citep{qwen3tech}}, for which there is no second base draw.

In all three models GRPO fixes several times as many questions as a second base draw. In Qwen and Llama its answers are no more often new to the base than a second draw's. In Gemma they are new more often, but mostly wrong: $18.9\%$ of its samples give a wrong answer the base never gave and $3.6\%$ a correct one, against $12.4\%$ and $0.4\%$ for a second base draw. A second GRPO seed makes $74$ to $82\%$ of the first seed's fixes, against $14$ to $23\%$ for a second base draw, so different RL runs largely fix the same questions, as \citet{duan2026fix} also find.

\begin{table}[!htbp]
\centering
\footnotesize
\setlength{\tabcolsep}{1.6pt}
\resizebox{\columnwidth}{!}{%
\begin{tabular}{@{}lrrrrrrr@{}}
\toprule
\textbf{Condition} & \textbf{Acc.} & \textbf{Maj.} & \textbf{Fixed} & \textbf{Broken} & \textbf{Novel} & \textbf{Settled} & \textbf{Lost} \\
\midrule
\multicolumn{8}{@{}l}{\textit{Qwen2.5-1.5B-Instruct}} \\
Base & $0.716$ & $0.815$ & -- & -- & -- & $0.35$ & -- \\
Second draw & $0.713$ & $0.807$ & $23$ & $30$ & $0.074$ & $0.37$ & $0.4$ \\
Base, $T{=}0.1$ & $0.736$ & $0.753$ & $21$ & $75$ & $0.050$ & $0.68$ & $2.2$ \\
Self-distill. & $0.707$ & $0.776$ & $26$ & $60$ & $0.071$ & $0.43$ & $1.8$ \\
RFT, 3 rounds & $0.722$ & $0.779$ & $26$ & $57$ & $0.072$ & $0.53$ & $2.2$ \\
Gold SFT & $0.543$ & $0.735$ & $65$ & $134$ & $0.339$ & $0.17$ & $10.7$ \\
Flip $40\%$ & $0.691$ & $0.793$ & $66$ & $85$ & $0.176$ & $0.39$ & $6.2$ \\
GRPO s42 & $0.825$ & $0.884$ & $85$ & $25$ & $0.075$ & $0.62$ & $0.7$ \\
GRPO s43 & $0.820$ & $0.869$ & $85$ & $38$ & $0.080$ & $0.64$ & $2.0$ \\
\midrule
\multicolumn{8}{@{}l}{\textit{Gemma-3-1B-IT}} \\
Base & $0.520$ & $0.602$ & -- & -- & -- & $0.39$ & -- \\
Second draw & $0.519$ & $0.611$ & $33$ & $25$ & $0.128$ & $0.39$ & $0.3$ \\
Self-distill. & $0.522$ & $0.600$ & $57$ & $59$ & $0.195$ & $0.40$ & $3.6$ \\
GRPO s42 & $0.644$ & $0.733$ & $155$ & $41$ & $0.226$ & $0.44$ & $3.8$ \\
GRPO s43 & $0.613$ & $0.722$ & $132$ & $28$ & $0.184$ & $0.36$ & $1.4$ \\
\midrule
\multicolumn{8}{@{}l}{\textit{Llama-3.2-1B-Instruct}} \\
Base & $0.479$ & $0.619$ & -- & -- & -- & $0.18$ & -- \\
Second draw & $0.483$ & $0.618$ & $47$ & $48$ & $0.185$ & $0.21$ & $0.0$ \\
GRPO s42 & $0.610$ & $0.725$ & $125$ & $33$ & $0.170$ & $0.30$ & $0.0$ \\
GRPO s43 & $0.607$ & $0.741$ & $134$ & $28$ & $0.166$ & $0.30$ & $0.0$ \\
\midrule
\multicolumn{8}{@{}l}{\textit{Qwen3-1.7B}} \\
Base & $0.712$ & $0.852$ & -- & -- & -- & $0.36$ & -- \\
GRPO & $0.871$ & $0.902$ & $81$ & $37$ & $0.068$ & $0.74$ & $2.6$ \\
\bottomrule
\end{tabular}}
\caption{Conditions from the same base against one base draw ($20 \times 869$).}
\label{tab:controls}
\end{table}

GRPO rarely breaks questions the base already solves (column \emph{lost}). In Qwen and Llama it breaks about as few as a second base draw, and in Qwen fewer than any change without RL. Gemma's main run breaks about as many as self-distillation, and its second seed fewer. With $20\%$ of Qwen's reward labels flipped, GRPO loses $2.9\%$ of these questions. With $60\%$ it collapses, fixing $2$ questions and breaking $699$, as \citet{rad2026ratefate} predict when wrong answers are rewarded more often than correct ones.

\subsection{The Matched Random Perturbation}
\label{app:random}

\begin{table}[t]
\centering
\small
\setlength{\tabcolsep}{3pt}
\resizebox{\columnwidth}{!}{%
\begin{tabular}{@{}lrrrrrr@{}}
\toprule
& \multicolumn{2}{c}{\textbf{Qwen}} & \multicolumn{2}{c}{\textbf{Gemma}} & \multicolumn{2}{c}{\textbf{Llama}} \\
\cmidrule(lr){2-3}\cmidrule(lr){4-5}\cmidrule(l){6-7}
& GRPO & Noise & GRPO & Noise & GRPO & Noise \\
\midrule
AUC of entropy, top $10\%$ KL & $0.93$ & $0.83$ & $0.95$ & $0.97$ & $0.85$ & $0.91$ \\
\quad noise at $1\times$ GRPO's norm & & $0.95$ & & $0.97$ & & $0.92$ \\
\quad noise at $30\times$ GRPO's norm & & $0.95$ & & $0.97$ & & $0.92$ \\
\quad noise at $100\times$ GRPO's norm & & $0.91$ & & $0.92$ & & $0.89$ \\
Top token changed, top $20\%$ entropy & $36\%$ & $58\%$ & $14.5\%$ & $14.2\%^{\dagger}$ & $25\%$ & $29\%$ \\
\quad elsewhere & $1.7\%$ & $9.3\%$ & $0.24\%$ & $0.10\%$ & $2.3\%$ & $1.1\%$ \\
First token's share of the KL & $0.7\%$ & $1.1\%$ & $21.4\%$ & $0.7\%$ & $8.9\%$ & $0.5\%$ \\
\bottomrule
\end{tabular}}
\caption{Where GRPO and a random weight change alter the output. Noise is matched to GRPO's KL unless marked. $^{\dagger}$Difference not significant. The row for changes elsewhere has no CI.}
\label{tab:structured_null}
\end{table}

\begin{table}[t]
\centering
\small
\setlength{\tabcolsep}{5pt}
\begin{tabular}{@{}lccc@{}}
\toprule
& \textbf{Qwen} & \textbf{Gemma} & \textbf{Llama} \\
\midrule
\multicolumn{4}{@{}l}{\textit{Random change, target KL}} \\
\quad $0.01$ & $0.0$--$0.3$ & $0.0$--$1.1$ & $0.0$--$0.1$ \\
\quad $0.03$ & $0.3$--$0.5$ & $0.3$--$2.5$ & $0.2$--$0.5$ \\
\quad $0.1$ & $1.9$--$3.7$ & $1.4$--$3.3$ & $1.8$--$2.0$ \\
\quad $0.3$ & $8.2$--$11.0$ & $5.9$--$6.8$ & $6.6$--$8.9$ \\
\quad $0.55$ & $18.8$--$21.5$ & $12.6$--$15.9$ & $12.2$--$16.5$ \\
\quad $1$ & $30.8$--$35.6$ & $24.4$--$29.2$ & $22.6$--$30.3$ \\
\quad at GRPO's KL & $17.8$--$20.4$ & $0.6$--$2.6$ & $1.0$--$1.2$ \\
\midrule
GRPO, final & \begin{tabular}[t]{@{}c@{}}$3.3$\\[-1pt]\scriptsize{(0.54)}\end{tabular} & \begin{tabular}[t]{@{}c@{}}$0.3$\\[-1pt]\scriptsize{(0.036)}\end{tabular} & \begin{tabular}[t]{@{}c@{}}$2.9$\\[-1pt]\scriptsize{(0.071)}\end{tabular} \\
GRPO, checkpoints & \begin{tabular}[t]{@{}c@{}}$1.1$--$3.9$\\[-1pt]\scriptsize{(0.18--0.52)}\end{tabular} & \begin{tabular}[t]{@{}c@{}}$0.2$--$1.6$\\[-1pt]\scriptsize{(0.04--0.06)}\end{tabular} & -- \\
GRPO with KL & \begin{tabular}[t]{@{}c@{}}$0.1$\\[-1pt]\scriptsize{(0.014)}\end{tabular} & -- & -- \\
\bottomrule
\end{tabular}
\caption{Share (\%) of changed top tokens outside the base's top five. Random rows give the range over three seeds, and learned changes show their KL below the share.}
\label{tab:kl_sweep}
\end{table}

The random weight change copies only the size of GRPO's update. For each weight matrix we draw Gaussian noise and rescale it to the norm of GRPO's change to that matrix, so it follows neither the direction nor the pattern of the update. Noise of this size changes the output much less than GRPO, so we also scale it up by $30$ and $100$, or until its KL from the base matches GRPO's. We then feed the same correct GRPO answers to the base, GRPO and the noisy model and compare their next-token distributions at each position.

The noise changes the output at the same kind of positions as GRPO (Table~\ref{tab:structured_null}). Base entropy predicts where the noise changes the output about as well as where GRPO does. At GRPO's KL it predicts the noise better in Gemma and Llama and worse in Qwen. Both change the base's top token mostly at its most uncertain positions. Qwen's run at Gemma's recipe, with the KL penalty, changes the output about $30$ times less than Qwen without the penalty (mean KL $0.017$ against $0.55$), and it cannot be told apart from noise matched to it. Entropy finds its largest changes with AUC $0.94$ for both, and it changes the top token at $13\%$ of the base's most uncertain positions against $15\%$ for the noise \mbox{(Table~\ref{tab:kl})}.

Both prefer uncertain positions, but they do not pick the same ones. Among positions where the base is about equally uncertain, the positions GRPO changes most are mostly not the ones the noise changes most (Spearman $0.10$ to $0.13$ within deciles of base entropy). In Gemma and Llama, GRPO also puts part of its change on the first token of the answer, where the noise changes almost nothing.

We also measure how much of the location a second GRPO seed shares. On the base's greedy answers to the first $100$ GSM8K-Platinum questions, we correlate GRPO's KL at each position with that of other changes (Spearman over positions). A second seed reaches $0.93$ in Gemma and $0.90$ in Llama. A random change at GRPO's KL reaches $0.87$ in Gemma, close to the second seed, but only $0.71$ in Llama and $0.75$ in Qwen. RFT reaches $0.81$ in Gemma, $0.81$ in Llama and $0.96$ in Qwen, and self-distillation $0.79$ in Gemma and $0.96$ in Qwen. In Gemma the base thus sets nearly all of the location that two GRPO runs share, while in Llama GRPO's own change adds to it.

Earlier work reads two properties as signs of RL: the new top tokens rank high under the base, and the change is concentrated on a few positions~\citep{sparse_but_critical2026}. Random changes of similar KL are as concentrated as GRPO's change in Gemma ($79$--$80\%$ of the change in the top $5\%$ of positions, against $75\%$) but less so in Llama ($40$--$45\%$ against $62\%$) and Qwen ($26$--$27\%$ against $54\%$). Whether new top tokens stay among the base's top five depends mainly on the size of the change (Table~\ref{tab:kl_sweep}). Below a KL of about $0.1$, both random changes and GRPO keep them there, and only Qwen's GRPO, the largest change, stays closer to the base than noise of its size.

\subsection{Inducing Uncertainty in the Base}
\label{app:causal}

Section~\ref{sec:location} shows that GRPO changes the output where the base is uncertain. We test whether this uncertainty itself draws GRPO's change by creating uncertainty at chosen positions and training GRPO again.

We chose seven positions in the base's answers, two or three per model (Table~\ref{tab:causal_app}). At each, we add a fixed bonus to the logit of a second token, so that the base picks it in $21$ to $69\%$ of cases. For example, at the first blank line in Gemma's answers the base then writes ``Final'' about half the time. The bonus stays on during training, so GRPO starts from this modified base. We train one GRPO run per position with the model's usual recipe, including the KL penalty. The penalty matters here, since a Gemma run without it makes the naturally uncertain \emph{step-by-step} position certain although the choice does not matter. After training we measure the probability of the biased token and how much GRPO changed the output at the position, compared with a random weight change of the same size.

\begin{table}[t]
\centering
\small
\setlength{\tabcolsep}{2.5pt}
\resizebox{\columnwidth}{!}{%
\begin{tabular}{@{}lrrrrrrr@{}}
\toprule
& \multicolumn{3}{c}{\textbf{$P$(biased token)}} & \multicolumn{2}{c}{\textbf{Acc.\ change}} & \multicolumn{2}{c}{\textbf{vs.\ random}} \\
\cmidrule(lr){2-4}\cmidrule(lr){5-6}\cmidrule(l){7-8}
\textbf{Biased vs.\ base's token} & base & GRPO & rand. & eval. & train & token & $+5$ \\
\midrule
\textit{Gemma} \\
\quad \emph{Final} vs.\ blank line & $0.48$ & $1.00$ & $0.14$ & $-12.3$ & $-0.7$ & $10.0$ & $5.2$ \\
\quad same, eval.\ reward$^b$ & $0.48$ & $0.39$ & $0.22$ & $-12.3$ & $-12.3$ & $0.5$ & $0.8$ \\
\quad indent vs.\ bullet & $0.56$ & $0.55$ & $0.65$ & $0.6$ & $1.0$ & $0.5$ & $1.0$ \\
\quad \emph{step by} vs.\ \emph{step-} & $0.48$ & $0.33$ & $0.61$ & $0.7$ & $1.1$ & $1.2$ & $0.6$ \\
\textit{Llama} \\
\quad \texttt{\#\#\#\#} vs.\ blank line & $0.67$ & $0.55$ & $0.63$ & $-38.7$ & $7.3^a$ & $2.4$ & $1.9$ \\
\quad \emph{we} vs.\ \emph{let} & $0.61$ & $0.64$ & $0.58$ & $-0.5$ & $-1.6$ & $0.7$ & $0.6$ \\
\textit{Qwen} \\
\quad \texttt{\#\#\#\#} vs.\ blank line & $0.21$ & $0.21$ & $0.18$ & $-24.1$ & $-1.8$ & $0.5$ & $1.2$ \\
\quad \emph{find the} vs.\ \emph{find out} & $0.69$ & $0.71$ & $0.74$ & $1.7$ & $1.7$ & $0.3$ & $0.4$ \\
\bottomrule
\end{tabular}}
\caption{Causal runs. Acc.\ change: points, from forcing the biased token. vs.\ random: GRPO's output change over a random one's. $^a$Correctness $-28.0$, format $+7.3$. $^b$Evaluation scorer as reward.}
\label{tab:causal_app}
\end{table}

\begin{table}[t]
\centering
\small
\begin{tabular}{@{}llrrr@{}}
\toprule
& \textbf{Gate} & $\mathbf{5\%}$ & $\mathbf{10\%}$ & $\mathbf{20\%}$ \\
\midrule
Qwen & entropy & $55$ & $63$ & $84$ \\
& KL & $80$ & $78$ & $101$ \\
& $\Delta\log p$ & $89$ & $95$ & $97^{a}$ \\
& random & $5$ & $11$ & $26$ \\
\midrule
Llama & entropy & $3$ & $21$ & $64$ \\
& KL & $56$ & $79$ & $69$ \\
& $\Delta\log p$ & $86$ & $86$ & $98^{a}$ \\
& random & $-18$ & $4$ & $16$ \\
\bottomrule
\end{tabular}
\caption{Share of GRPO's gain (\%) when its token is taken at the given share of positions, chosen by each score. $^{a}$Ties at zero give token shares of $20.1\%$ and $16.2\%$.}
\label{tab:gate_scores}
\end{table}

In Gemma, the indent and \emph{step-by-step} choices do not change the reward, and GRPO keeps both close to the modified base. The choice of ``Final'' also does not change the reward, but GRPO raises its probability from $0.48$ to $1.00$, mostly by changing the text before the position: in $83\%$ of its answers the modified base itself then gives ``Final'' a probability above $0.9$. With the evaluation scorer as the reward, under which ``Final'' costs $12$ points, the probability ends at $0.39$.

In Llama, the choice of ``we'' does not change the reward, and GRPO keeps it close to the modified base. The biased ``\texttt{\#\#\#\#}'' leads to early answers and so changes the reward. Here GRPO changes the output $2.4$ times as much as the random change and no longer writes a number right after ``\texttt{\#\#\#\#}''.

In Qwen, neither choice changes the training reward, and GRPO keeps both close to the modified base.

\subsection{Weights and Representations}
\label{app:weights}

Three checks look at the weights and hidden states. Transplanting the four most-changed \texttt{down\_proj} matrices of Qwen's update (layers $20$--$23$) into the base recovers only $4\%$ of the majority-vote gain, less than a random slice of four layers ($56\%$). All MLP changes together, at three quarters of their size, recover most of the greedy gain ($98\%$ in Qwen, $82\%$ in Gemma). The hidden states change little: most probes trained on Qwen's base states still work on GRPO's states ($8$ of $10$ at $82$--$96\%$ of their accuracy on the base), and mid-layer CKA~\citep{kornblith2019cka} between base and GRPO states is at least $0.99$ in Qwen, Gemma and Llama's tool-block run.

\section{Lockstep Sampling: The Gate}
\label{app:lockstep}

The gate lets GRPO write the next token only where the base is uncertain, and lets the base write the rest. We report how much of GRPO's gain this recovers, where $0\%$ is the base and $100\%$ is GRPO. Gemma's share is the lowest because part of its gain lies at the confident first token, where the gate never lets GRPO write~\mbox{(Section~\ref{sec:shapes})}. The uncertainty threshold is the $80$th percentile of the base's entropy on its own answers. Sampling uses $T{=}0.7$ and top-$p$ $0.9$, with up to $1{,}024$ tokens for Qwen and Gemma and $512$ for Llama, whose answers are shorter. A shorter cap would cut off many of Gemma's GRPO answers.

Shares from one set of a few hundred questions are noisy and can differ by $30$ to $60$ points between sets. We therefore run the gate on two or three independent sets per model and pool them, weighting each set by its number of samples. Qwen and Gemma have $1{,}200$ pooled samples per condition and Llama $2{,}000$. The pooled shares have standard errors of $10$ to $18$ points.

To test whether the gain needs GRPO's token or only its positions, we keep the gated positions and replace GRPO's token with one of the base's: its top token, its second choice, or, where GRPO departs from the base, another of its top tokens (Table~\ref{tab:runnerup}). Only GRPO's own token raises accuracy above the base in every run.

Most of the gate's gain comes from positions where the base's top token is a word rather than a digit. At positions where the base's top token is a digit, the gate recovers only about a fifth of Qwen's gain and almost none of Llama's. A stricter gate, at the base's $10\%$ most uncertain positions, recovers less of the gain in all three models.

With a second training seed, Gemma's gate recovers $55\%$ of the gain against $25\%$ at random positions, and the fork curves of Gemma and Llama match those of the first seed.

Scores that need the trained GRPO model find the gain at fewer positions than the base's entropy. \citet{huang2026beyondmagnitude} pick positions by the KL between the two models or by how much GRPO lowers the base's token. We ran both once, on one $400$-question set each for Qwen and Llama, but not on Gemma (Table~\ref{tab:gate_scores}). Each share there has a standard error of about $15$ points.

\begin{table*}[t]
\centering
\footnotesize
\setlength{\tabcolsep}{3pt}
\begin{tabular}{@{}l rrrr c rrrr c rrrr@{}}
\toprule
& \multicolumn{4}{c}{\textbf{Qwen}} && \multicolumn{4}{c}{\textbf{Gemma}} && \multicolumn{4}{c}{\textbf{Llama}} \\
\cmidrule{2-5}\cmidrule{7-10}\cmidrule{12-15}
& GRPO & PM & GRPO$^{*}$ & Corr. && GRPO & PM & GRPO$^{*}$ & Corr. && GRPO & PM & GRPO$^{*}$ & Corr. \\
\midrule
$k = 1$ & $32.8$ & $42.0$ & $33.0$ & $39.1$ && $69.6$ & $34.2$ & $73.0$ & $35.8$ && $47.3$ & $34.1$ & $48.4$ & $37.3$ \\
$k = 2$ & $47.1$ & $43.7$ & $47.8$ & $51.3$ && $80.7$ & $29.8$ & $82.5$ & $52.6$ && $57.5$ & $41.3$ & $58.4$ & $45.3$ \\
$k = 3$ & $47.9$ & $43.7$ & $49.6$ & $48.7$ && $78.9$ & $30.4$ & $80.3$ & $59.1$ && $64.1$ & $37.7$ & $65.8$ & $49.1$ \\
$k = 5$ & $54.6$ & $46.2$ & $55.7$ & $60.0$ && $86.3$ & $39.8$ & $85.4$ & $76.6$ && $73.7$ & $35.3$ & $74.5$ & $62.7$ \\
$k = 10$ & $68.9$ & $45.4$ & $71.3$ & $80.9$ && $87.6$ & $31.7$ & $87.6$ & $91.2$ && $86.2$ & $39.5$ & $87.0$ & $84.5$ \\
\midrule
Forks to full path & $21.3$ & -- & $21.1$ & $14.4$ && $7.3$ & -- & $7.2$ & $8.6$ && $7.7$ & -- & $7.6$ & $11.4$ \\
Questions & $119$ & $119$ & $115$ & $115$ && $161$ & $161$ & $137$ & $137$ && $167$ & $167$ & $161$ & $161$ \\
\bottomrule
\end{tabular}
\caption{Fix rates (\%) with the first $k$ forks forced to GRPO's token, the probability-matched alternative (PM) or a correct base sample's token (Corr.). GRPO$^{*}$: GRPO's tokens on the questions that have a correct base sample.}
\label{tab:fork_controls}
\end{table*}

\section{Forks, Features and Steering}
\label{app:forks_all}

\subsection{Fork Injection and Alternative Tokens}
\label{app:forks}

Table~\ref{tab:fork_controls} shows how many correctable questions become correct when we force a token at the first $k$ forks of the base's greedy answer. Besides GRPO's token, we force two tokens the base could produce itself. The \emph{probability-matched} token is the base's token, other than its top token, whose probability is closest to that of GRPO's token. The \emph{correct-base} token is the token of a correct answer the base sampled itself. At ten forks GRPO's tokens fix more questions than the probability-matched token in every model. In Qwen they fix no more than the correct-base tokens.

With a single forced fork the comparison is noisier. GRPO's token beats the base's best alternative token in Gemma and Llama, but not significantly in Qwen ($p = 0.065$). A selector that uses only the base, choosing among its top three tokens by majority vote over four continuations of each, matches GRPO in Qwen and Llama but not in Gemma. Llama's single-fork and selector results use its tool-block run (Appendix~\ref{app:toolblock}).

\phantomsection\label{app:negative}Pushing the base toward GRPO's transition words (Table~\ref{tab:semantics}) with a logit bias at its uncertain positions recovers about half of the gain in Qwen and Gemma and none in Llama, within the noise of $200 \times 2$ samples.

\subsection{Features at the Fork}
\label{app:features}

We ask whether GRPO's choices at the forks can be reproduced by adding to the base a few features that both models share, that is, whether GRPO chooses with features the base already has. We test this in Gemma and Qwen. For Llama no public SAE reconstructs its states well (it explains $15\%$ of their variance).

In Gemma, ten latents of a crosscoder trained on both models~\citep{lindsey2024crosscoders} (BatchTopK~\citep{bussmann2024batchtopk}, $16{,}384$ latents, layers $8$ to $22$) reproduce GRPO's choice. Added to the base, the ten that most push its first token from ``Okay'' to ``Let'' raise the probability of ``Let'' from $7\%$ to $85\%$, close to GRPO's $86\%$, in one run, and raise sampled accuracy from $52.7\%$ to $64.2\%$, against $56.1\%$ for ten random latents, in a second run.

In Qwen, ten latents of a public SAE \mbox{(\texttt{Geaming/Qwen2.5-1.5B-Instruct\_SAEs},} residual stream after layer $24$, $24{,}576$ latents) chosen the same way reproduce only part of GRPO's choices. On held-out forks they turn the base's token into GRPO's about a quarter of the time, against $4\%$ for random latents, and raise the base's fix rate from $6\%$ to $12\%$, while GRPO's own token fixes $41\%$. Under the KL penalty they reproduce even less.

Part of the rest of Qwen's change is a global direction, its mean activation shift over all positions rather than at the forks. Added to the base, it closes about half of the accuracy gap to GRPO. Under the KL penalty the same direction changes the answer format but not accuracy.

\subsection{Shift Consistency and Steering}
\label{app:steering}

We measure how similar GRPO's activation changes at the forks are across questions, and whether one steering vector reproduces them (Table~\ref{tab:steering}). GRPO's \emph{shift} at a fork is the difference between its residual state and the base's. \emph{Shift consistency} measures how similar these shifts are across questions, and the \emph{common-direction share} how much of them lies along their mean. A steering vector adds a mean difference of residual states, such as GRPO against base, at every position of one layer. Layer and strength are chosen on held-out training questions.

In Gemma the shift is consistent and is at the opening \emph{Okay}$\to$\emph{Let}, and one steering vector recovers $55$--$60\%$ of the gain. This opening switches between two answer styles, and the boxed \LaTeX{} style is $18$ points more accurate. Forcing ``Let'' alone recovers $82\%$ of the gain, against $9\%$ in Qwen. When the first token is fixed in the prompt, outside the loss, two further Gemma runs show the same. With ``Let'' fixed, the base already reaches the main run's accuracy. With ``Okay'' fixed during training, GRPO still starts $36\%$ of its answers with ``Let'' when the token is no longer fixed, against $3\%$ for the base.

Qwen's shift is less consistent and mostly lies along its global direction, and steering recovers $35$--$37\%$. Llama's shift is at the opening \emph{To}$\to$\emph{Step}, which accounts for only about a fifth of its gain, and no steering vector beats a second base draw. The base never samples this opening: it gives ``Step'' a probability of $0.3\%$ as the first token, which top-$p$ sampling cuts, so it appears in none of the base's $34{,}760$ samples. GRPO's first update already favours ``Step'' at most forks, and Llama's format reward rewards this style.  Trained steering vectors~\citep{sinii2025small, cai2026learningtosteer} recover more than these mean differences.

\begin{table}[!htbp]
\centering
\small
\setlength{\tabcolsep}{2.5pt}
\begin{tabular}{lrrr}
\toprule
& \textbf{Gemma} & \textbf{Qwen} & \textbf{Llama} \\
\midrule
Shift consistency & $0.93$--$0.95$ & $0.64$--$0.73$ & $0.83$--$0.86$ \\
\quad layers & $13$--$24$ & $14$--$26$ & $8$--$15$ \\
\multicolumn{4}{l}{\textit{Common-direction share}} \\
\quad at the fork & $0.89$ & $0.46$ & $0.34$ \\
\quad elsewhere & $0.09$ & $0.55$ & $0.19$ \\
\multicolumn{4}{l}{\textit{First-token forks}} \\
\quad all greedy forks & $97.8\%$ & $3.0\%$ & $35.6\%$ \\
\quad injection sets & $98\%$ & $4\%$ & $89\%$ \\
Steering layer & $13$ & $22$ & $14$ \\
Steering recovery & $55$--$60\%$ & $35$--$37\%$ & none \\
\bottomrule
\end{tabular}
\caption{Shift consistency, common-direction share and steering recovery per model.}
\label{tab:steering}
\end{table}

\subsection{Seeds and Training Time}
\label{app:seeds}

\begin{table}[t]
\centering
\small
\setlength{\tabcolsep}{3pt}
\resizebox{\columnwidth}{!}{%
\begin{tabular}{@{}lrrrr@{}}
\toprule
& \multicolumn{2}{c}{\textbf{Llama}} & \multicolumn{2}{c}{\textbf{Gemma}} \\
\cmidrule(lr){2-3}\cmidrule(l){4-5}
\textit{Second run vs.\ first seed (\%)} & seed & random & seed & random \\
\midrule
Departs where the first seed departs & $63$ & $39$ & $48$ & $42$ \\
Same token, where both depart & $93$ & $74$ & $91$ & $82$ \\
\quad expected if both took base's 2nd choice & $81$ & -- & $81$ & -- \\
\quad first seed's token not base's 2nd choice & $79$ & -- & $71$ & -- \\
\midrule
& \multicolumn{2}{c}{\textbf{Qwen}} & \multicolumn{2}{c}{\textbf{Gemma}} \\
\cmidrule(lr){2-3}\cmidrule(l){4-5}
\textit{Checkpoint, share of training (\%)} & prefers & on top & prefers & on top \\
\midrule
$10\%$ & $72$ & $38$ & $58$ & $28$ \\
$30\%$ & $90$ & $66$ & $82$ & $59$ \\
$50\%$ & $97$ & $84$ & $91$ & $73$ \\
$75$--$80\%$ & $100$ & $96$ & $97$ & $90$ \\
\bottomrule
\end{tabular}}
\caption{Top: a second seed and a random weight change compared with the first seed, at the first seed's departures. Bottom: share of the final model's departures where a checkpoint already prefers the final token more than the base does, and where that token is already its top token. Qwen's last checkpoint is at $75\%$, Gemma's at $80\%$.}
\label{tab:seeds}
\end{table}

This section compares GRPO's token choices across two seeds and across checkpoints saved during training.

To compare models token by token, we give every model the same text, the base's greedy answers to all $869$ test questions. At each position we compare the model's top next token with the base's. We call a position where they differ a \emph{departure}.

We have a second GRPO run with a different seed for Gemma and Llama. Qwen's was not kept. For comparison we use two random weight changes as large as the first run's change, measured by KL. The second seed departs at $63\%$ of the first seed's departures in Llama and $48\%$ in Gemma, against $39\%$ and $42\%$ for the random change (Table~\ref{tab:seeds}). Where both seeds depart, they pick the same token in $93\%$ (Llama) and $91\%$ (Gemma) of cases, against $74\%$ and $82\%$ for the random change. Most of GRPO's tokens are the base's second choice, and two runs that always took that token would agree in $81\%$ of cases. Where the first seed's token is not the base's second choice, the seeds agree in $79\%$ (Llama) and $71\%$ (Gemma) of cases. The first ten forks of correctable questions give similar results.

For Qwen and Gemma we saved checkpoints during training. At each departure of the final model, we check two things in each checkpoint: whether it already prefers the final token more than the base does, and whether that token is already its top choice. By the middle of training, the checkpoint prefers the final token at $91$ to $97\%$ of departures. The final token becomes the top choice later, and earlier where the base already gave it almost as much probability as its own top choice. At $13\%$ of Qwen's and $23\%$ of Gemma's departures, the final token is the top choice at some checkpoint and then loses that place before the end of training.

\section{RFT and Post-Training Forensics}
\label{app:rft}

\begin{table}[t]
\centering
\small
\setlength{\tabcolsep}{3pt}
\resizebox{\columnwidth}{!}{%
\begin{tabular}{lrrrrrr}
\toprule
& & \textbf{\% of} & \textbf{top token} & \multicolumn{2}{c}{\textbf{shared shift}} & \textbf{forks at} \\
& \textbf{gain} & \textbf{GRPO} & \textbf{changed} & \textbf{fork} & \textbf{else} & \textbf{1st token} \\
\midrule
Qwen RFT & $+1.9$ & $22$ & $9.4$ & $0.37$ & $0.13$ & $36$ \\
Qwen RFT${\times}3$ & $+0.6$ & $6$ & $14.3$ & $0.54$ & $0.14$ & $61$ \\
Qwen GRPO & $+8.5$ & & $32.7$ & $0.46$ & $0.55$ & $3.0$ \\
Gemma RFT & $+0.5$ & $4$ & $11.6$ & $0.20$ & $0.20$ & $3$ \\
Gemma GRPO & $+12.4$ & & $14.6$ & $0.89$ & $0.09$ & $97.8$ \\
Llama RFT & $+2.4$ & $19$ & $12.9$ & $0.32$ & $0.35$ & --- \\
Llama GRPO & $+13.1$ & & $18.8$ & $0.34$ & $0.19$ & $35.6$ \\
\bottomrule
\end{tabular}}
\caption{RFT against GRPO on GSM8K. Qwen's one-round and GRPO gains are pooled over the $1{,}738$ gate samples.}
\label{tab:rft}
\end{table}

\subsection{Rejection-Sampling Fine-Tuning}
\label{app:rft_tokens}

RFT trains the base on its own correct answers. On GSM8K we sample $8$ answers per training question and keep the first correct one, and on Countdown we keep up to four correct answers of $8$ per task. Training uses GRPO's learning rate (Table~\ref{tab:hyperparams}). RFT therefore sees about $7$k examples, while GRPO sees about $120$k sampled answers in one epoch on GSM8K. For Qwen, the $4.5\%$ of questions whose answer the strict scorer cannot extract are left out. Self-distillation is trained like RFT, but on the first answer that matches the base's most common answer, so it does not check whether answers are correct. Three-round RFT, in Qwen only, repeats RFT three times, each round sampling from the current model on a different third of the training questions.

One round of RFT gains at most a fifth as much as GRPO and changes fewer of the base's top tokens (Table~\ref{tab:rft}). Its gain is large enough to locate only in Qwen, where the gate recovers $75\%$ of it, against $25\%$ at random positions, with an uncertainty of about $\pm 40$ points. Three-round RFT makes about as many updates as GRPO ($468$ against $467$) but gains only $0.6$ points and breaks more questions than it fixes (Table~\ref{tab:controls}). Its tokens at the forks fix as many errors as the tokens of a correct base answer: on the $65$ questions it gets right and the base gets wrong, forcing its tokens at the first ten forks fixes $91\%$. Most of its forks are at the first token, and half of them are \emph{To}$\to$\emph{First}.

On the base's greedy answers to the first $100$ GSM8K-Platinum questions, at positions where both runs change the base's top token, RFT and self-distillation choose the same token about as often as two GRPO runs with different seeds do ($82\%$ in Gemma, $90\%$ in Llama). RFT and GRPO choose the same token less often (Table~\ref{tab:levels}). In Qwen the base's most common answer is correct for $88\%$ of the training questions, so RFT and self-distillation train on largely the same answers. On all $869$ questions, RFT and GRPO agree more often, but only about as often as expected if both took the base's second choice. Where GRPO's token is not the base's second choice, RFT picks it much less often than a second GRPO seed does (Table~\ref{tab:seeds}).

\subsection{Weight Forensics}
\label{app:forensics}

RFT changes the weights more than GRPO but the output less. Its weight change is $1.3$ to $2.6$ times as large as GRPO's, while GRPO's change moves the next-token distribution $11$ to $19$ times more per squared norm of the weight change (Table~\ref{tab:levels}). \citet{shiromani2026leverage} compare the same measure across released checkpoints. The two weight changes are also almost orthogonal to each other (cosines $0.011$, $0.013$ and $-0.006$ in Qwen, Gemma and Llama), as~\citet{nikolich2026geometry} find for online GRPO.

\begin{table}[t]
\centering
\small
\setlength{\tabcolsep}{5pt}
\begin{tabular}{@{}lrr@{}}
\toprule
& \textbf{Cosine} & $\boldsymbol{p}$ \\
\midrule
\textit{Qwen} \\
\quad GRPO & $24.6$ & $0.002$ \\
\quad GRPO, $20\%$ flipped & $14.9$ & $0.020$ \\
\quad GRPO, $40\%$ flipped & $9.8$ & $0.089$ \\
\quad GRPO, $60\%$ flipped & $-9.0$ & $0.91$ \\
\quad RFT & $3.7$ & $0.12$ \\
\textit{Gemma} \\
\quad GRPO & $9.7$ & $\le 0.001$ \\
\quad RFT & $-0.1$ & $0.52$ \\
\textit{Llama} \\
\quad GRPO & $27.6$ & $0.008$ \\
\quad GRPO, no format reward$^{\dagger}$ & $8.6$ & $\le 0.001$ \\
\quad RFT & $-0.2$ & $0.54$ \\
\bottomrule
\end{tabular}
\caption{Cosine ($\times 10^{-3}$) between each run's final weight change and the base's first GRPO step. $p$: share of $1{,}000$ steps with shuffled rewards whose cosine is at least as high. Flipped: share of reward labels flipped in training. $^{\dagger}$Trained with the tool block.}
\label{tab:forensics}
\end{table}

We also check whether a weight change points where the reward pushes. As that direction we take the base's first GRPO step, the gradient of GRPO's loss at the base's weights, computed but never applied (Section~\ref{sec:setup}). We compute the cosine between each run's final weight change and this step, and compare it with the cosines for $1{,}000$ versions of the step in which the rewards are shuffled among each question's answers. Every GRPO run's cosine is higher than its shuffled ones, and no RFT run's is (Table~\ref{tab:forensics}).

\begin{table}[t]
\centering
\small
\setlength{\tabcolsep}{6pt}
\begin{tabular}{@{}lrrrr@{}}
\toprule
& \multicolumn{2}{c}{\textbf{Correctness}} & \multicolumn{2}{c}{\textbf{Log length}} \\
\cmidrule(lr){2-3}\cmidrule(l){4-5}
& GRPO & RFT & GRPO & RFT \\
\midrule
Qwen & $0.02$ & $-0.06$ & $-0.27$ & $0.38$ \\
Gemma & $0.14$ & $0.05$ & $-0.48$ & $0.13$ \\
Llama$^{\dagger}$ & $0.16$ & $-0.01$ & $-0.13$ & $0.45$ \\
\bottomrule
\end{tabular}
\caption{How much each run's weight change favours correct and longer answers. $^{\dagger}$Tool-block run.}
\label{tab:implicit}
\end{table}

We also ran the test on Qwen runs trained with $20$, $40$ and $60\%$ of the reward labels flipped (Table~\ref{tab:forensics}). The cosine falls as more labels are flipped, as the analysis of \citet{rad2026ratefate} predicts, and at $60\%$, where training collapses, it is below the shuffled mean. There is one run per flip rate.

Finally, we ask which answers each weight change favours. For an answer $y$, we take how much more likely the trained model makes it than the base, $\log p_\text{tuned}(y) - \log p_\text{base}(y)$. We compute this for $20$ base answers to each of $200$ questions and, within each question, relate it to features of the answers, such as whether the answer is correct and how long it is (Table~\ref{tab:implicit}).

GRPO's change favours correct answers in Gemma and Llama. RFT's change does so much less, and it favours longer answers in all three models, while GRPO's favours shorter ones. In Qwen, GRPO's change favours a boxed answer rather than a correct one. Qwen's base already answers $75\%$ of these questions correctly, and its run has no KL penalty. In Gemma the opening words matter most, but the weight on correctness remains when they are taken into account.

\section{Other Models and Tasks}
\label{app:other}

\subsection{Other Base Models}
\label{app:raw}
\label{app:scale}

We repeat parts of the analysis on Qwen2.5-1.5B without instruction tuning and on Qwen2.5-3B and 7B trained on MATH.

\paragraph{Qwen2.5-1.5B without instruction tuning.} We train it on GSM8K with Qwen-Instruct's recipe, and it reaches $78.9\%$ greedy accuracy. We prompt it with ``Question: \ldots{} Answer:'', because under the chat template the base is correct in only $5.7\%$ of samples and GRPO mostly learns the assistant format. As for Qwen-Instruct, the gate recovers $95\%$ of the gain against $27\%$ at random positions ($200 \times 2$ samples), GRPO's tokens fix $76\%$ of $407$ correctable questions within ten forks against $37\%$ for the base's best alternative token, and the most frequent fork transition is \emph{find}$\to$\emph{determine}. Unlike in Qwen-Instruct, GRPO's answers fall outside the base's support more often than a second draw's ($11.5\%$ against $2.2\%$).

\paragraph{Qwen2.5-3B and 7B.} We train both with GRPO on MATH~\citep{hendrycks2021math} for one epoch over each model's own unsolved training problems, at learning rate $10^{-6}$ without a KL term, and analyse them only through their behaviour. For the 3B, a plateau rule on $300$ validation problems selected step $95$, and we also report step $178$ from a continuation.

At 3B, sample accuracy on $1{,}000$ test problems rises from $68.9\%$ to $71.1\%$ at step $95$ and $71.2\%$ at step $178$, while majority-vote accuracy stays at $0.80$--$0.81$. At 7B it rises from $78.7\%$ to $79.2\%$. A second base draw matches the base in both. Across five answer scorers the gains range from $+1.0$ to $+2.3$ points at 3B and $+0.5$ to $+1.3$ at 7B, and we report the reward's extractor.

At 3B, GRPO fixes about as many majority answers as it breaks ($38$ and $37$ at step $95$, against $24$ and $21$ for a second draw), its samples fall outside the base's answer support no more often than a second draw's ($0.11$ against $0.12$), and the share of problems at accuracy $0$ or $1$ rises from $0.37$ to $0.52$. At both sizes, the greedy decodes of the base and GRPO differ mostly by synonym swaps such as \emph{solve}$\to$\emph{determine}, rarely at the first token, and GRPO's activation shift is no more aligned with a common direction at the forks than at random earlier positions.

\subsection{Countdown}
\label{app:countdown}

In Countdown~\citep{pan2025tinyzero} the model gets three or four numbers and a target, and must write an arithmetic expression that uses each number exactly once and equals the target. For example, from $2$, $7$ and $9$ with target $25$, a correct answer is $2 \times 9 + 7$. Only $+$, $-$, $\times$, $\div$ and parentheses are allowed, the expression goes inside answer tags, and the reward is $1$ if it is valid and hits the target and $0$ otherwise.

We train Qwen2.5-1.5B- and 3B-Instruct, Llama and Gemma with the same GRPO recipe for one epoch over $4{,}000$ three-number and $4{,}000$ four-number tasks ($500$ updates). We evaluate on $500$ new tasks of each size, with $20$ samples per task. RFT is matched to GRPO in tasks, learning rate and number of updates, and trains on up to four correct samples of eight per task.

\begin{table}[!htbp]
\centering
\small
\setlength{\tabcolsep}{3.5pt}
\begin{tabular}{@{}lrrrrrr@{}}
\toprule
& \multicolumn{3}{c}{\textbf{3 numbers}} & \multicolumn{3}{c}{\textbf{4 numbers}} \\
\cmidrule(lr){2-4}\cmidrule(lr){5-7}
& base & GRPO & RFT & base & GRPO & RFT \\
\midrule
Qwen-1.5B & $10.1$ & $85.4$ & $26.3$ & $1.6$ & $28.9$ & $3.7$ \\
Qwen-3B & $27.5$ & $88.1$ & $38.0$ & $5.2$ & $32.4$ & $7.3$ \\
Llama & $2.3$ & $75.4$ & $24.3$ & $0.3$ & $28.7$ & $2.3$ \\
Gemma & $2.5$ & $75.7$ & $16.3$ & $0.2$ & $26.6$ & $1.6$ \\
\bottomrule
\end{tabular}
\caption{Countdown accuracy (\%), $20$ samples on $500$ tasks per level. A second base draw differs from the base by at most $1.5$ points.}
\label{tab:cd_acc}
\end{table}

GRPO raises accuracy far more than RFT on both task sizes (Table~\ref{tab:cd_acc}). The gain is not only the answer format: when the Llama and Gemma bases do write an answer in tags it is almost always wrong, while GRPO's is almost always right. Letting the bases write up to $4{,}096$ tokens does not change their accuracy.

The gate recovers most of the gain in Qwen-1.5B, Qwen-3B and Llama, but not in Gemma (Table~\ref{tab:cd_main}). In Gemma the gain is at positions where GRPO departs from a confident base, and choosing positions by GRPO's own change recovers all of it. In all four models, GRPO changes the base's top token mostly where the base is uncertain, as a random change of the same size does.

In Qwen-3B every fork is the same word swap, \emph{achieve} or \emph{solve} to \emph{create}, and one steering vector recovers most of the gain ($69\%$). \citet{zhou2026locked} find, for Qwen2.5-3B trained with RLVR on this task, that the likelihood changes $11$ to $16$ times more before the first arithmetic operation than after it. Forcing GRPO's token at the first fork fixes no more tasks than forcing the base's second choice. Over more forks GRPO's tokens pull ahead of every alternative: at ten forks they fix $41.9\%$ of the $332$ correctable tasks, against $23.8$ to $27.6\%$ for the alternatives ($p \le 2 \cdot 10^{-6}$, Table~\ref{tab:cd_forks}).

\begin{table}[t]
\centering
\small
\setlength{\tabcolsep}{2.5pt}
\resizebox{\columnwidth}{!}{%
\begin{tabular}{@{}rrrrrrrr@{}}
\toprule
\textbf{Forks} & \textbf{GRPO} & \textbf{Best alt.} & $p$ & \textbf{Prob.-matched} & $p$ & \textbf{Correct base} & $p$ \\
\midrule
$1$ & $23.8$ & $21.7$ & $0.55$ & $21.7$ & $0.55$ & $21.8$ & $0.26$ \\
$2$ & $19.9$ & $20.8$ & $0.84$ & $20.5$ & $0.92$ & $21.8$ & $1.00$ \\
$3$ & $23.5$ & $20.8$ & $0.42$ & $20.5$ & $0.36$ & $23.1$ & $0.69$ \\
$5$ & $28.3$ & $21.1$ & $0.04$ & $22.0$ & $0.06$ & $23.4$ & $0.08$ \\
$10$ & $41.9$ & $25.6$ & $2{\cdot}10^{-7}$ & $23.8$ & $3{\cdot}10^{-7}$ & $27.6$ & $2{\cdot}10^{-6}$ \\
\bottomrule
\end{tabular}}
\caption{Qwen-3B on three-number Countdown: share (\%) of the $332$ correctable tasks fixed when the first $k$ forks are forced to GRPO's token or to an alternative, with exact McNemar tests against GRPO's tokens. Correct base: a correct base sample's token, on the $308$ tasks that have one.}
\label{tab:cd_forks}
\end{table}

RFT changes fewer of the base's top tokens than GRPO. GRPO's weight change is aligned with the base's first Countdown gradient step in Qwen-1.5B but not in Qwen-3B.

Some tasks are never solved by the base in $296$ samples. In the Qwen models they carry little of GRPO's gain, but in Llama and Gemma they carry $38\%$ and $61\%$ of the four-number gain. Almost all of this gain is on tasks that can be solved with addition and subtraction alone, and almost all of GRPO's correct answers there use only $+$ and $-$. The Llama and Gemma bases solve such tasks in about $0.5\%$ of samples, and they fail mostly on format, with cut-off answers, missing answer tags or numbers that were not given, rather than on arithmetic. At that rate many tasks are expected to show no success in $296$ samples, about as many as we observe. A task with no base success in $296$ samples is therefore no evidence that RL solved something new.

\FloatBarrier
\section{Concurrent Work}
\label{app:concurrent}

Three papers that appeared while this work was in progress test related questions. \citet{zhang2026whatrlbrings} borrow the RL model's token only where the greedy choices of Qwen3-4B-Base and its RL-trained version differ, about $4\%$ of positions, and recover about $90\%$ of the gain on AIME, while the opening token alone recovers about a third. They also find that the base's confidence predicts where the two models differ and that the base's own greedy token at these positions recovers little. We reach the same split with different evidence: a random weight change of equal size is predicted equally well, and GRPO's token is compared with the base's best alternative and a correct answer's token. \citet{chaudhry2026rlordata} compare GRPO with rejection-sampling fine-tuning on the same prompts and verifier and find that GRPO wins by $8$ to $11$ points, while an iterated variant closes only about $30\%$ of the gap, in line with Section~\ref{sec:rft}. \citet{altaf2026rank} show that rank measures of fine-tuning updates need a random update of the same size as a reference, the argument we make for location and token-rank statistics in Section~\ref{sec:location}.

\end{document}